\pdfoutput=1
\documentclass[10pt,twocolumn,letterpaper]{article}

\usepackage[pagenumbers]{cvpr}      %

\definecolor{cvprblue}{rgb}{0.21,0.49,0.74}
\usepackage[pagebackref,breaklinks,colorlinks,allcolors=cvprblue]{hyperref}
\usepackage{url}
\usepackage{enumitem}
\usepackage{subcaption}
\usepackage{booktabs}
\usepackage{multirow}
\usepackage[table]{xcolor}

\usepackage{tabularx}
\usepackage{array}
\usepackage{amsmath}
\usepackage{amssymb}

\usepackage[most]{tcolorbox}
\usepackage{pifont}
\usepackage{wrapfig}
\newtcolorbox{myquote}{
  colback=gray!5!white,      %
  colframe=gray!60!black,    %
  boxrule=0.5pt,             %
  arc=3pt,                   %
  left=8pt, right=8pt,       %
  top=6pt, bottom=6pt,       %
  fontupper=\itshape         %
}

\def\confName{CVPR}
\def\confYear{2027}

\title{EmoWeave: Unified Affective Image Manipulation via Emotion-Aware Understanding and Generation}

\author{%
Wen Yin$^{1,2}$\quad Zhan Lu$^{2,\dagger}$\quad Jiajun Tang$^{2}$\quad Tao He$^{1}$\\
Zheng Lian$^{3}$\quad Binghao Ren$^{2}$\quad Jinwei Chen$^{2}$\quad Qingnan Fan$^{2,\dagger}$\\[4pt]
$^{1}$University of Electronic Science and Technology of China\\
$^{2}$vivo BlueImage Lab\quad $^{3}$Tongji University\quad $^{\dagger}$Corresponding authors
}

\begin{document}
\twocolumn[{%
\renewcommand\twocolumn[1][]{#1}%
\maketitle
\begin{center}
    \centering
    \captionsetup{type=figure}
    \includegraphics[width=\textwidth]{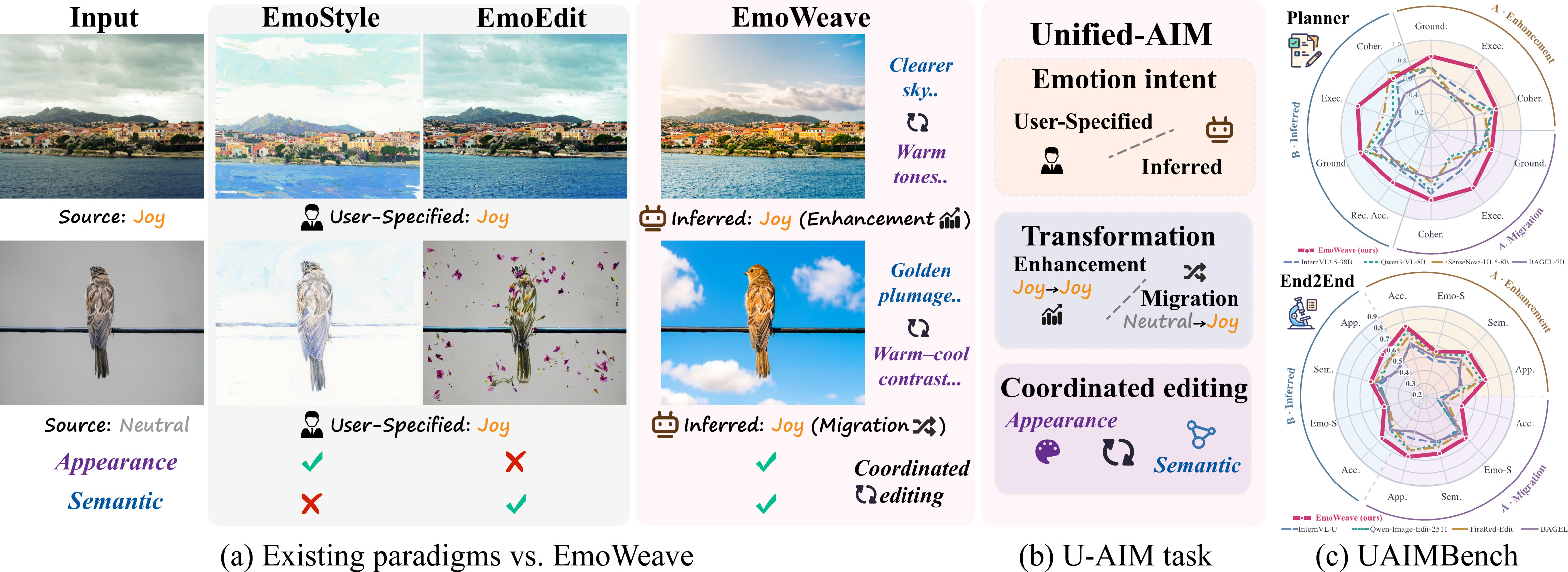}
    \captionof{figure}{
    \textbf{(a)} Existing methods edit either appearance or semantics toward a user-specified emotion, whereas EmoWeave infers the intent and coordinates both.
    \textbf{(b)} U-AIM unifies user-specified and inferred emotional intents, enhancement and migration, and coordinated semantic and appearance editing.
    \textbf{(c)} Planning and end-to-end results on UAIMBench with user-specified (A) and inferred (B) targets.
    }
    \label{fig:intro}
\end{center}%
}]
\begin{abstract}
Affective Image Manipulation (AIM) edits images to evoke intended emotions, yet existing methods typically assume a user-specified target emotion and do not explicitly require semantic and appearance edits to be coordinated. We introduce Unified Affective Image Manipulation (\textbf{U-AIM}), which follows a user-specified target emotion or recommends one, coordinates semantic and appearance edits toward it, and explicitly models emotion enhancement and migration. As general-purpose models tend to over-rely on existing visual cues when planning, we construct dedicated supervision for coordinated planning and execution. We propose Heterogeneous Coordinated Retrieval Augmentation (\textbf{HCRA}), which integrates emotion knowledge from affective image data with real editing experience from retouching data, retrieving evidence conditioned on the textual source state and emotional intent to jointly construct semantic and appearance instructions. With HCRA, we build \textbf{UAIM-14K} for training and \textbf{UAIMBench} for evaluating planning and end-to-end editing under inferred and user-specified emotional intents. We further develop \textbf{EmoWeave}, a unified multimodal model trained in two decoupled stages for planning and execution. Experiments on UAIMBench show that EmoWeave outperforms the evaluated unified multimodal baselines and applicable AIM methods in planning quality and end-to-end editing. Code and data will be released.
\end{abstract}

\section{Introduction}
Photographs convey not only visual content but also emotional intent, which shapes how viewers perceive captured scenes.
Affective Image Manipulation (AIM) aims to modify images according to emotional intents, enabling them to evoke specific affective responses~\citep{yang2025emoedit}.
However, emotional intents are abstract and do not directly specify which visual elements should change.
The same emotion may require different visual changes across images, so editing decisions must account for the source content and context.
AIM therefore requires translating abstract emotional intents into image-specific editing decisions guided by source content and context.
Existing AIM methods express target emotions through appearance adjustments~\citep{fu2022language, liu2018emotional, wang2013affective, weng2023affective, yang2026emostyle}, semantic modification~\citep{yang2025emoedit}, or agent-based planning with tool execution~\citep{mao2026emoagent}.
However, these approaches typically assume a user-specified target emotion and do not explicitly model how content and appearance edits should be coordinated toward a shared emotional goal.
Therefore, AIM requires not only emotion understanding but also the ability to infer editing intent and translate it into coherent edits.

To this end, we introduce Unified Affective Image Manipulation (\textbf{U-AIM}), which unifies emotional intent, emotion transformation, and coordinated editing in one task (Fig.~\ref{fig:intro}b).
U-AIM follows a user-specified target emotion or recommends one otherwise, and coordinates semantic and appearance edits toward it.
It further explicitly models the emotion transformation, where enhancement strengthens the source emotion and migration shifts it to another.

Realizing U-AIM requires a model to understand emotional cues, plan coordinated edits, and execute them.
Unified multimodal models (UMMs) integrate understanding and generation within a single model, providing a natural foundation for this process~\citep{deng2025bagel, tian2026internvlu, sensenova2026sensenovau1}.
However, like general-purpose vision-language models (VLMs), UMMs tend to over-rely on visual cues already present in the source image when planning edits (\S\ref{subsec_ablation}), yielding conservative plans that in turn limit coordinated editing.
This motivates dedicated supervision for coordinated planning and for editing execution, together with their decoupled training.

Coordinated editing requires coherent emotional plans whose semantic and appearance edits jointly convey the target emotion.
Existing affective image datasets provide emotion knowledge but lack editing pairs~\citep{yang2023emoset, guo2026emoverse}, whereas a professional retouching dataset provides real editing experience but lacks emotion labels~\citep{guo2026veraretouch}.
Moreover, prior retrieval-augmented planning and instruction-generation methods retrieve one type of evidence~\citep{mao2026emoagent, rap, navrag}, without coordinating heterogeneous evidence.
We thus propose Heterogeneous Coordinated Retrieval Augmentation (\textbf{HCRA}), which grounds supervision in real edits reflecting human preferences and retrieves evidence across both sources, conditioned on the textual source state and emotional intent, to jointly construct semantic and appearance instructions.
With HCRA, we construct~\textbf{UAIM-14K}, linking source images, emotional intents, coordinated instructions, and edited results to supervise planning and execution.
We further introduce~\textbf{UAIMBench} to evaluate planning and editing under inferred and user-specified intents.

Building on this supervision, we develop \textbf{EmoWeave} based on SenseNova-U1.5~\citep{sensenova2026sensenovau1}, integrating affective reasoning, editing planning, and image editing within a single UMM.
EmoWeave is trained in two decoupled stages, first for coordinated planning and then for editing execution, with disjoint trainable parameters.
Experiments on UAIMBench show that EmoWeave outperforms evaluated UMM baselines and applicable AIM methods in planning quality and end-to-end performance (Fig.~\ref{fig:intro}c).
Comparisons with direct VLM planning and ablations further validate HCRA.

Our main contributions are as follows:
\begin{itemize}[leftmargin=*,noitemsep,topsep=2pt]
\item We introduce U-AIM, a unified task formulation that connects model-inferred or user-specified emotional intents with coordinated semantic and appearance editing, supporting both emotion enhancement and migration.
\item We propose HCRA to construct coordinated planning supervision from retrieved affective evidence, and build UAIM-14K and UAIMBench for training and evaluation.
\item We develop EmoWeave, which unifies emotional intent inference, editing-instruction generation, and coordinated image editing within a single UMM. Extensive experiments demonstrate its effectiveness and consistent advantages over existing UMM baselines and AIM methods.
\end{itemize}

\begin{figure*}[t]
    \centering
    \vspace{-10pt}
    \includegraphics[width=\linewidth]{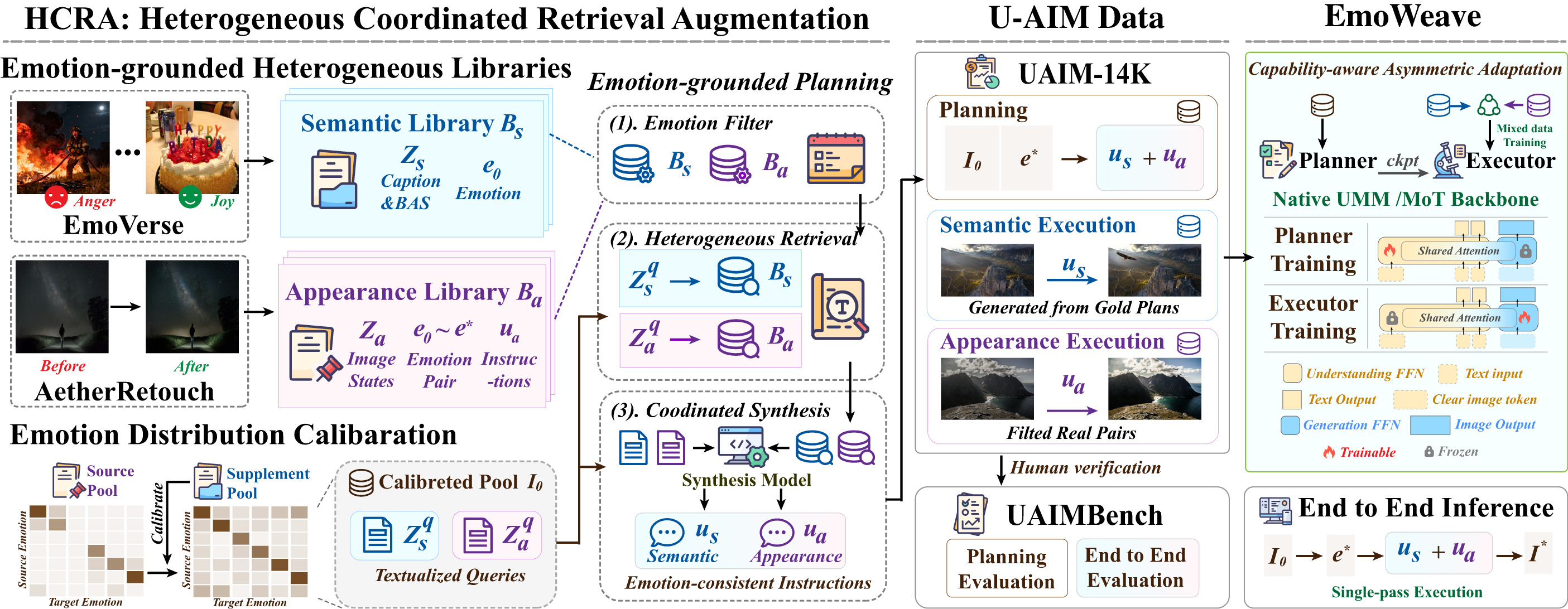}
    \vspace{-10pt}
    \caption{
    Overview of U-AIM.
    HCRA constructs emotion-grounded supervision and evaluation,
    while EmoWeave performs unified emotional planning and editing using UAIM-14K.
    UAIMBench evaluates planning and editing under inferred and user-specified intents.
    }
    \label{fig:framework}
    \vspace{-10pt}
\end{figure*}
\section{Related Work}

\noindent\textbf{Affective Image Manipulation.}
Affective image manipulation (AIM) edits images to evoke target emotions, unlike retouching methods that optimize perceptual quality or aesthetics~\citep{gharbi2017deep,zeng2022learning,guo2026veraretouch}.
Appearance-level methods transfer color, tone, or style~\citep{peng2015mixed,chen2020image,fu2022language,weng2023affective,yang2026emostyle}, while content-level methods edit or generate emotion-related objects, expressions, and scenes~\citep{yang2024emogen,yang2025emoedit,lin2025make,zhang2026affective,luo2026llm}; both typically require a user-specified target and do not explicitly plan coordinated semantic and appearance edits.
EmoAgent~\citep{mao2026emoagent} plans edits with GPT-4o agents and external tools, but also requires a user-specified target and does not explicitly require consistency across tools' edits.
In contrast, U-AIM also recommends targets when none are given and distinguishes enhancement from migration, and EmoWeave learns coordinated planning and execution in one UMM.

\noindent\textbf{Retrieval-Augmented Supervision Construction.}
For U-AIM, supervision must link emotional intents to coordinated edits.
Existing retouching datasets provide real editing pairs without emotion labels~\citep{bychkovsky2011learning,liang2021ppr10k,guo2026veraretouch}, whereas affective datasets lack executable edits~\citep{yang2023emoset,guo2026emoverse}.
Editing planners distill supervision from MLLMs~\citep{xplanner,planstopixels} without emotion grounding, and retrieval-augmented methods retrieve one type of evidence, such as emotion factors~\citep{mao2026emoagent}, past experiences~\citep{rap}, or scene descriptions~\citep{navrag}, without coordinating heterogeneous evidence.
HCRA couples emotion knowledge with real editing experience to jointly construct semantic and appearance instructions.

\noindent\textbf{Unified Multimodal Models.}
Recent unified multimodal models integrate visual understanding, reasoning, and generation within a shared architecture~\citep{sensenova2026sensenovau1,deng2025bagel,xie2025showo2,fu2026lance,tian2026internvlu}. Compared with pipelines that separately connect vision-language models and image generators, unified models avoid transferring intermediate decisions across independently optimized components. This makes native UMMs a suitable backbone for U-AIM, which requires emotional understanding, planning, and image synthesis in one model.

\section{Methodology}
\subsection{Unified Affective Image Manipulation}
\label{sec:problem_definition}

\noindent\textbf{Problem Definition.}
We formalize \textit{Unified Affective Image Manipulation} (U-AIM) as a task that connects emotional intent determination, coordinated planning, and image editing.
Given a source image $I_0$ and an optional user-specified target emotion $e_\mathrm{user}$, U-AIM produces an edited image $I^*$ that conveys the target emotion $e^*$:
\begin{equation}
I^*=\mathcal{F}(I_0,e^*),\quad e^*=
\begin{cases}
e_{\mathrm{user}}, & \text{if provided}, \\
g(I_0), & \text{otherwise},
\end{cases}
\label{eq:U-AIM_task}
\end{equation}
where $g(\cdot)$ denotes the inference of a suitable target emotion from the source image.
Let $e_0$ denote the source emotion conveyed by $I_0$, which may be \texttt{Neutral}.
U-AIM encompasses two types of affective manipulation:
(a) \textit{enhancement}, which strengthens the existing emotion when $e_0 = e^*$, and (b) \textit{migration}, which shifts the image toward a different target emotion when $e_0 \neq e^*$.
Both are unified as image editing conditioned on the target emotion $e^*$.

\noindent\textbf{Overview.}
We realize U-AIM through emotion-grounded planning and unified visual execution. An overview of our approach is shown in Fig.~\ref{fig:framework}.
A planner $\varphi$ produces an editing plan $P=(u_s,u_a)$ from the source image $I_0$ and target emotion $e^*$ (inferred or provided as defined in Eq.~\ref{eq:U-AIM_task}), where $u_s$ and $u_a$ specify semantic- and appearance-level edits, respectively.
A unified operator $D$ executes both instructions to produce the edited image:
\begin{equation}
P=\varphi(I_0,e^*),\qquad
I^*=D(I_0,u_s,u_a).
\label{eq:pipeline}
\end{equation}
This decomposition separates emotion-aware planning from visual realization while explicitly coordinating semantic- and appearance-level edits.

\subsection{HCRA: Heterogeneous Coordinated Retrieval Augmentation}
Learning U-AIM requires supervision that links emotional intent to coordinated semantic- and appearance-level edits. As shown in Fig.~\ref{fig:framework}, HCRA constructs such supervision in three stages: building emotion-grounded heterogeneous libraries (\S\ref{subsubsec_library}), calibrating their emotion distributions for enhancement and migration (\S\ref{subsubsec_distribution}), and generating planning annotations that, together with semantic- and appearance-editing data, form UAIM-14K (\S\ref{subsubsec_U-AIM}).
\subsubsection{Emotion-Grounded Heterogeneous Libraries}
\label{subsubsec_library}

Since no single data source jointly provides emotional intent, visual state, and editing operations, we organize AetherRetouch~\citep{guo2026veraretouch} and EmoVerse~\cite{guo2026emoverse} into two complementary retrieval memories for semantic and appearance editing. AetherRetouch provides real image transformation pairs with appearance-editing instructions but lacks explicit emotion grounding, whereas EmoVerse provides emotion-related semantic knowledge without executable edits:
\begin{equation}
B_s=\{(Z_s,e_{0})\}, \qquad
B_a=\{(I,Z_a,e_{0},e^*,u_a,I^*)\},
\label{eq:libraries}
\end{equation}
where $B_s$ and $B_a$ denote the semantic and appearance retrieval memories, respectively.

\begin{itemize}[leftmargin=*,noitemsep]
\item \textbf{Semantic library $B_s$}, built from EmoVerse, provides emotion-grounded semantic evidence through $Z_s$, constructed from semantic descriptions and B-A-S annotations paired with emotion label $e_{0}$. To obtain a compact and representative retrieval memory, we embed $Z_s$ and apply MiniBatch K-Means clustering to reduce redundancy while preserving emotion-semantic coverage.

\item \textbf{Appearance library $B_a$}, built from AetherRetouch, retains editing pairs $(I,I^*)$, appearance instructions $u_a$, textualized visual states $Z_a$, and emotion labels $e_{0},e^*$ estimated from $I$ and $I^*$, respectively.
Each $Z_a$ captures scene content, mood, tonal and color attributes, and region-level visual states, linking the image state, target emotion, and executable appearance edits.
\end{itemize}

We unify all emotion annotations into the Ekman Six Emotion Space~\citep{ekman}. The representations $Z_s$ and $Z_a$ are embedded and indexed with FAISS~\citep{FAISS} to construct the corresponding retrieval indices. Together, the two libraries provide complementary evidence for emotion-grounded planning (details in the Appendix).

\subsubsection{Emotion Distribution Calibration}
\label{subsubsec_distribution}

We construct the source training pool primarily from AetherRetouch, whose professionally edited image pairs reflect real-world photographic practice.
However, its emotion distribution reflects common editing preferences, limiting coverage of U-AIM scenarios.
We therefore calibrate this distribution to broaden visual and emotional diversity while preserving photographic realism.

Based on the emotion annotations in the appearance-editing resources (\S\ref{subsubsec_library}), we observe that Appearance library $B_a$ is dominated by enhancement cases, \ie $e_{0}=e^*$.
We retain these editing pairs, supplement underrepresented emotions with diverse samples from EmoVerse, and incorporate neutral-source cases to construct migration supervision.
The calibrated source pool $\mathcal{S}$ is defined as
\begin{equation}
\mathcal{S} = \mathcal{S}_a^{e} \cup \mathcal{S}_a^{0} \cup \mathcal{S}_e,
\label{eq:calibrated_source_pool}
\end{equation}
where $\mathcal{S}_a^{e}$ and $\mathcal{S}_a^{0}$ denote non-neutral and neutral source cases from AetherRetouch, respectively.
$\mathcal{S}_e$ contains supplementary images from EmoVerse covering underrepresented emotion categories.

Supplementation follows the two scenarios: \textit{enhancement} ($e_{0}=e^*$) keeps the source emotion as the target, while \textit{migration} ($e_{0}\neq e^*$) assigns a different one. When the target is recommended, it is either the emotion already present (\textit{enhancement}) or, for neutral sources $\mathcal{S}_a^{0}$, the emotion conveyed by the professional edit (\textit{migration}); \textit{migration} from a non-neutral source always takes a user-specified target.
Sampling quotas are detailed in the Appendix.

Fig.~\ref{fig:transition_matrix} shows the resulting source-target emotion coverage after calibration, where diagonal and off-diagonal entries correspond to \textit{enhancement} and \textit{migration}, respectively. The calibrated pool balances realistic photographic priors with broader U-AIM scenario coverage, providing the source basis for subsequent supervision construction.

\begin{figure}[t]
\vspace{-0pt}
\centering
\includegraphics[width=\linewidth]{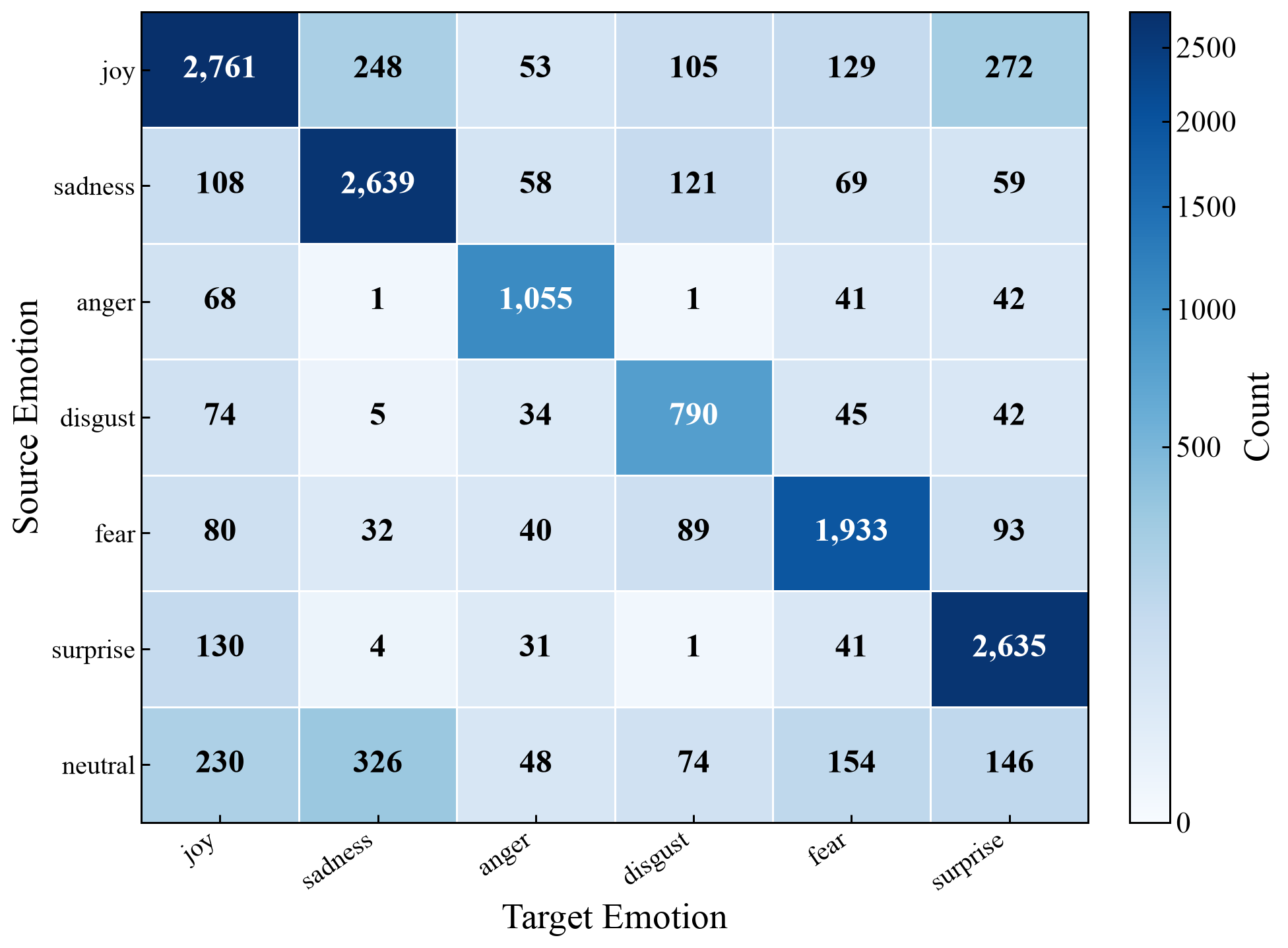}
\vspace{-15pt}
\caption{Calibrated source-target emotion transition matrix.}
\label{fig:transition_matrix}
\vspace{-15pt}
\end{figure}
\subsubsection{UAIM-14K: Unified Affective Image Manipulation Supervision}
\label{subsubsec_U-AIM}

Given the calibrated source pool, HCRA retrieves emotion-grounded evidence from $B_s$ and $B_a$ to construct coordinated semantic- and appearance-level supervision.

For each source image $I_0$, we derive textualized query representations $Z_s^q$ and $Z_a^q$, aligned with the representations indexed in $B_s$ and $B_a$. These queries retrieve emotion-consistent evidence via a retriever $\mathcal{R}$, which is synthesized with the target emotion to produce the edits,
\begin{equation}
(u_s,u_a)=\Psi\big(e^*, Z_s^q, Z_a^q, \mathcal{R}(Z_s^q,B_s), \mathcal{R}(Z_a^q,B_a)\big),
\label{eq:egra_generation}
\end{equation}
yielding the planning tuple $(I_0,e_{0},e^*,u_s,u_a)$ by a reasoning model $\Psi$ (\eg, DeepSeek-V4-Pro~\citep{deepseekai2026deepseekv4}). Before similarity search, $e^*$ filters candidates associated with the target emotion, while retrieval is performed using $Z_s^q$ and $Z_a^q$.
We additionally collect the reasoning behind target emotion as auxiliary supervision to support target emotion recommendation.

We compare reasoning models and input modalities in \S\ref{subsec_ablation}.
Experiments show that directly conditioning on raw images reduces planning quality, motivating HCRA to use textualized visual states and retrieved evidence for plan generation.
The resulting planning annotations, selected appearance-editing pairs, and semantic-editing pairs generated by a strong editing model from gold plans together constitute \textbf{UAIM-14K}, providing supervision for both planning and editing execution.
We further construct \textbf{UAIMBench} through sample filtering and manual review to evaluate planning and end-to-end editing under both model-inferred and user-specified emotional intents.

\subsection{EmoWeave: Unified AIM with Capability-Aware Adaptation}
\label{sec:emoweave}
We build \textbf{EmoWeave} on a native unified multimodal backbone and train it in two decoupled stages to integrate emotional intent determination, coordinated planning, and image editing, as shown in Fig.~\ref{fig:framework}.

\noindent\textbf{Planner Adaptation.}
Using the planning supervision in UAIM-14K, we impose the mapping $(I_0,e^*)\rightarrow(u_s,u_a)$ described in \S\ref{subsubsec_U-AIM} into the planner $\varphi$.
We train the planner $\varphi$ to acquire emotion-related knowledge for interpreting emotional intent and generating coordinated editing instructions.
During this stage, we freeze the executor to preserve its visual generation capabilities while adapting the planner for emotion-grounded understanding and planning.

\noindent\textbf{Executor Adaptation.}
Starting from the planner-adapted checkpoint, we freeze the planner $\varphi$ and the shared layers of the Mixture-of-Transformers architecture, updating only the generation-specific components of the executor $D$ to preserve emotion-grounded planning capabilities.
We mix semantic- and appearance-editing pairs from UAIM-14K to learn the mappings $(I_0,u_s)\rightarrow I_s$ and $(I_0,u_a)\rightarrow I_a$ within the same executor.
At inference, we jointly condition the executor on the coordinated instructions $(u_s,u_a)$ to generate a single edited image $I^*$ incorporating both semantic and appearance changes in a single editing pass, $I^*=D(I_0,u_s,u_a)$.
This joint execution relies on coordinated instruction pairs in UAIM-14K and the base model's ability to follow composite instructions, and is validated end-to-end (\S\ref{subsec_end_val}).

\section{Experiments}\label{sec_exp}
\subsection{Experimental Setup}\label{subsec_setup}

\noindent\textbf{Implementation.}
EmoWeave is built on SenseNova-U1.5-8B-MoT-Preview~\citep{sensenova2026sensenovau1} and trained in two stages on 8$\times$H20 GPUs. DeepSeek-V4-Pro \citep{deepseekai2026deepseekv4} generates both instructions from textual states and retrieved evidence. The planner is trained on UAIM-14K (14,907 samples) for 2 epochs with a learning rate of $5\times10^{-5}$ while freezing generation modules. The executor is then initialized from the planner checkpoint and trained for 1 epoch at $1\times10^{-5}$ on 23,333 editing pairs, including 13,537 appearance and 9,796 semantic editing pairs, with the understanding modules frozen. At inference, one planner call produces $(u_s,u_a)$, followed by a single unified editing pass.

\noindent\textbf{Benchmark.}
UAIMBench contains 600 images: 250 from AetherRetouch~\citep{guo2026veraretouch} and 350 from EmoVerse~\citep{guo2026emoverse}. The former includes 144 enhancement and 106 migration cases. Reference source and target emotions are fixed during benchmark construction using EEmo-Logic~\citep{gao2026eemo} and dataset annotations. Scenario A provides the target emotion (325 samples), whereas Scenario B requires the model to infer it (275 samples). Planner evaluation uses all 600 samples, while end-to-end evaluation uses a stratified subset of 200 (111 in Scenario A and 89 in Scenario B).
All benchmark samples are disjoint from the training data.

\noindent\textbf{Baselines.}
We compare with emotion-oriented methods EmoEdit~\citep{yang2025emoedit}, EmoStyle~\citep{yang2026emostyle}, and VeraRetouch~\citep{guo2026veraretouch}; general image editors FireRed-Edit~\citep{fireredimageedit2026} and Qwen-Image-Edit-2511~\citep{qwenimageedit2025}; and unified multimodal models BAGEL~\citep{deng2025bagel} and InternVL-U~\citep{tian2026internvlu}. Target-conditioned methods are evaluated only when applicable. In Scenario B, no baseline receives the reference target emotion or our planner outputs. Planner baselines further include InternVL3.5-8B/38B~\citep{wang2025internvl35}, Qwen3-VL-8B/32B~\citep{bai2025qwen3vl}, SenseNova-U1.5-8B~\citep{sensenova2026sensenovau1}, InternVL-U~\citep{tian2026internvlu}, and BAGEL-7B~\citep{deng2025bagel}, all evaluated zero-shot under the same task specification.

\noindent\textbf{Metrics.}
End-to-end metrics include EmoACC (target-emotion accuracy),
Emo-S (target-emotion probability gain), Semantic and Appearance
(blind 1--10 ratings by GPT-5.5 and Gemini-3.1-Pro), and
UniPercept Aesthetic and Quality~\citep{cao2025unipercept}.
Planner metrics cover target recommendation accuracy, state
grounding, executability, instruction coherence, and overall
quality, macro-averaged over six emotions.

More details on implementation, benchmark construction, and metrics are provided in the Appendix.

\subsection{End-to-End Evaluation on UAIMBench}\label{subsec_end_val}
\noindent\textbf{Quantitative Results.}
\begin{table}[t]
\centering
\caption{
\textbf{Comparison of end-to-end editing with inferred targets (Scenario B).}
No target emotion is provided.
}
\label{tab:autonomous_edit}
\setlength{\tabcolsep}{1pt}
\renewcommand{\arraystretch}{1}
\small
\begin{tabular}{lcccc}
\toprule
\textbf{Method}
& \textbf{EmoACC}
& \textbf{Emo-S}
& \textbf{Semantic}
& \textbf{Appearance}\\
\midrule

VeraRetouch-Auto
& \textbf{0.6629}
& \underline{-0.0037}
& 4.7641
& 4.8202\\

FireRed-Edit
& 0.5393
& -0.0366
& \underline{5.9407}
& 5.8307\\

Qwen-Image-Edit-2511
& \underline{0.5730}
& -0.0160
& 5.5562
& \underline{5.9102}\\

BAGEL
& \underline{0.5730}
& -0.0258
& 5.8596
& 4.7865\\

InternVL-U
& 0.5618
& -0.0087
& 5.5050
& 4.8942\\

\midrule
\rowcolor{blue!8}
\textbf{EmoWeave}
& \textbf{0.6629}
& \textbf{0.0411}
& \textbf{6.3146}
& \textbf{6.5449}\\

\bottomrule
\end{tabular}
\vspace{-12pt}
\end{table}
As shown in Tab.~\ref{tab:autonomous_edit} and Tab.~\ref{tab:end2end_assigned},
EmoWeave consistently achieves leading performance in emotional intent alignment and editing quality with both user-specified and inferred targets.
In Scenario B, EmoWeave matches the strongest baseline in EmoACC while achieving stronger emotion realization and editing quality, demonstrating effective manipulation with inferred targets.
In Scenario A, EmoWeave achieves the strongest emotional alignment and semantic--appearance editing performance on both tasks, with larger gains in migration where the two editing levels must be jointly coordinated.

\begin{table*}[t]
\centering
\caption{
\textbf{Comparison of end-to-end editing with user-specified targets (Scenario A).}
Semantic evaluates semantic editing quality, while Appearance evaluates
appearance retouching quality.
}
\label{tab:end2end_assigned}
\vspace{-5pt}
\setlength{\tabcolsep}{7pt}
\renewcommand{\arraystretch}{1}
\small
\begin{tabular}{lcccccc}
\toprule
\textbf{Method}
& \textbf{EmoACC} $\uparrow$
& \textbf{Emo-S} $\uparrow$
& \textbf{Semantic} $\uparrow$
& \textbf{Appearance} $\uparrow$
& \textbf{Aesthetic} $\uparrow$
& \textbf{Quality} $\uparrow$ \\
\midrule

\multicolumn{7}{l}{
\textbf{(a) Emotion Enhancement}
} \\

EmoEdit
& 0.5763
& -0.0119
& 5.0000
& 5.5254
& 59.2754
& 59.9831 \\

EmoStyle
& 0.4915
& -0.1543
& 4.2542
& 3.8051
& \underline{63.3453}
& 56.2246 \\

VeraRetouch-Auto
& 0.6610
& 0.0129
& 5.6864
& 6.5339
& 61.8199
& 63.4322 \\

FireRed-Edit
& 0.6780
& 0.0704
& 5.9481
& 6.2744
& 62.3384
& \textbf{69.8342} \\

Qwen-Image-Edit-2511
& \underline{0.7288}
& \underline{0.0718}
& \underline{6.4322}
& \underline{6.6356}
& 62.0742
& 65.4534 \\

BAGEL
& 0.6271
& 0.0337
& 6.0000
& 4.8136
& 46.7479
& 47.3114 \\

InternVL-U
& 0.6102
& -0.0367
& 5.6540
& 5.0064
& 55.1290
& 59.5720 \\

\midrule
\rowcolor{blue!8}
\textbf{EmoWeave}
& \textbf{0.7627}
& \textbf{0.1170}
& \textbf{6.8305}
& \textbf{6.9661}
& \textbf{63.8729}
& \underline{66.1653} \\

\midrule

\multicolumn{7}{l}{
\textbf{(b) Emotion Migration}
} \\

EmoEdit
& 0.3654
& 0.1676
& 4.5673
& 5.2885
& 57.9351
& 60.1154 \\

EmoStyle
& 0.2308
& 0.1097
& 4.1635
& 3.8846
& \underline{68.6490}
& 59.7260 \\

VeraRetouch-Style
& 0.2308
& 0.0828
& 4.5385
& 5.8462
& 64.7861
& 62.5481 \\

FireRed-Edit
& \underline{0.3846}
& \underline{0.2128}
& \underline{6.1335}
& 6.3776
& \textbf{69.2161}
& \textbf{70.6406} \\

Qwen-Image-Edit-2511
& 0.3077
& 0.1337
& 5.9038
& \underline{6.4327}
& 63.6274
& \underline{65.2692} \\

BAGEL
& 0.3462
& 0.2048
& 5.6442
& 4.8462
& 46.9760
& 48.5721 \\

InternVL-U
& 0.3077
& 0.1546
& 5.7534
& 5.4343
& 58.7927
& 59.6054 \\

\midrule
\rowcolor{blue!8}
\textbf{EmoWeave}
& \textbf{0.5000}
& \textbf{0.3177}
& \textbf{6.6346}
& \textbf{6.8942}
& 62.6923
& 64.8510 \\

\bottomrule
\end{tabular}

\end{table*}
\begin{table*}[t]
\centering
\caption{
\textbf{Comparison of emotion-grounded planning quality.}
Scenario B infers the target emotion, while Scenario A specifies it.
}
\label{tab:planner_quality}
\vspace{-5pt}
\setlength{\tabcolsep}{8pt}
\renewcommand{\arraystretch}{1}
\small
\begin{minipage}{\textwidth}
\centering
\textbf{Scenario B: Inferred Target Emotion}
\vspace{2pt}

\resizebox{\textwidth}{!}{
\begin{tabular}{lccccc}
\toprule

\textbf{Method}
& \textbf{Recommend Acc.} $\uparrow$
& \textbf{State Grounding} $\uparrow$
& \textbf{Executability} $\uparrow$
& \textbf{Instruction Coherence} $\uparrow$
& \textbf{Overall Quality} $\uparrow$ \\

\midrule

InternVL3.5-8B
& 0.4861
& 0.6764
& 0.3972
& 0.6524
& 0.6173
\\

InternVL3.5-38B
& \underline{0.5571}
& 0.6784
& 0.3560
& 0.6447
& 0.6075
\\

Qwen3-VL-8B
& 0.4974
& \underline{0.7712}
& 0.4440
& \underline{0.7284}
& 0.6944
\\

Qwen3-VL-32B
& 0.4571
& 0.7398
& 0.3733
& 0.6966
& 0.6688
\\

\midrule

SenseNova-U1.5-8B
& 0.4685
& 0.7662
& \underline{0.5508}
& \textbf{0.7872}
& \underline{0.7425}
\\

InternVL-U
& 0.4764
& 0.6968
& 0.4509
& 0.6721
& 0.6457
\\

BAGEL-7B
& 0.5311
& 0.5897
& 0.4321
& 0.4950
& 0.5413
\\

\midrule

\rowcolor{blue!8}
\textbf{EmoWeave Planner}
& \textbf{0.7236}
& \textbf{0.8262}
& \textbf{0.8579}
& 0.7126
& \textbf{0.8121}
\\

\bottomrule
\end{tabular}
}

\end{minipage}
\vspace{5pt}

\begin{minipage}{0.9\textwidth}
\centering
\textbf{Scenario A: User-Specified Target Emotion}
\vspace{2pt}

\resizebox{\textwidth}{!}{
\begin{tabular}{lcccc}
\toprule

\textbf{Method}
& \textbf{State Grounding} $\uparrow$
& \textbf{Executability} $\uparrow$
& \textbf{Instruction Coherence} $\uparrow$
& \textbf{Overall Quality} $\uparrow$ \\

\midrule

InternVL3.5-8B
& 0.6108
& 0.3765
& 0.6215
& 0.5955
\\

InternVL3.5-38B
& 0.6381
& \underline{0.5521}
& \underline{0.7106}
& \underline{0.6701}
\\

Qwen3-VL-8B
& 0.6645
& 0.3842
& 0.6951
& 0.6500
\\

Qwen3-VL-32B
& \underline{0.6978}
& 0.2957
& 0.6388
& 0.6251
\\

\midrule

SenseNova-U1.5-8B
& 0.6844
& 0.4237
& 0.6033
& 0.6357
\\

InternVL-U
& 0.6455
& 0.4074
& 0.6364
& 0.6078
\\

BAGEL-7B
& 0.5447
& 0.4801
& 0.5215
& 0.5503
\\

\midrule

\rowcolor{blue!8}
\textbf{EmoWeave Planner}
& \textbf{0.7624}
& \textbf{0.8263}
& \textbf{0.7696}
& \textbf{0.7952}
\\

\bottomrule
\end{tabular}
}
\end{minipage}
\vspace{-8pt}
\end{table*}
\begin{figure*}[t]
    \centering
    \vspace{-5pt}
    \includegraphics[width=\textwidth]{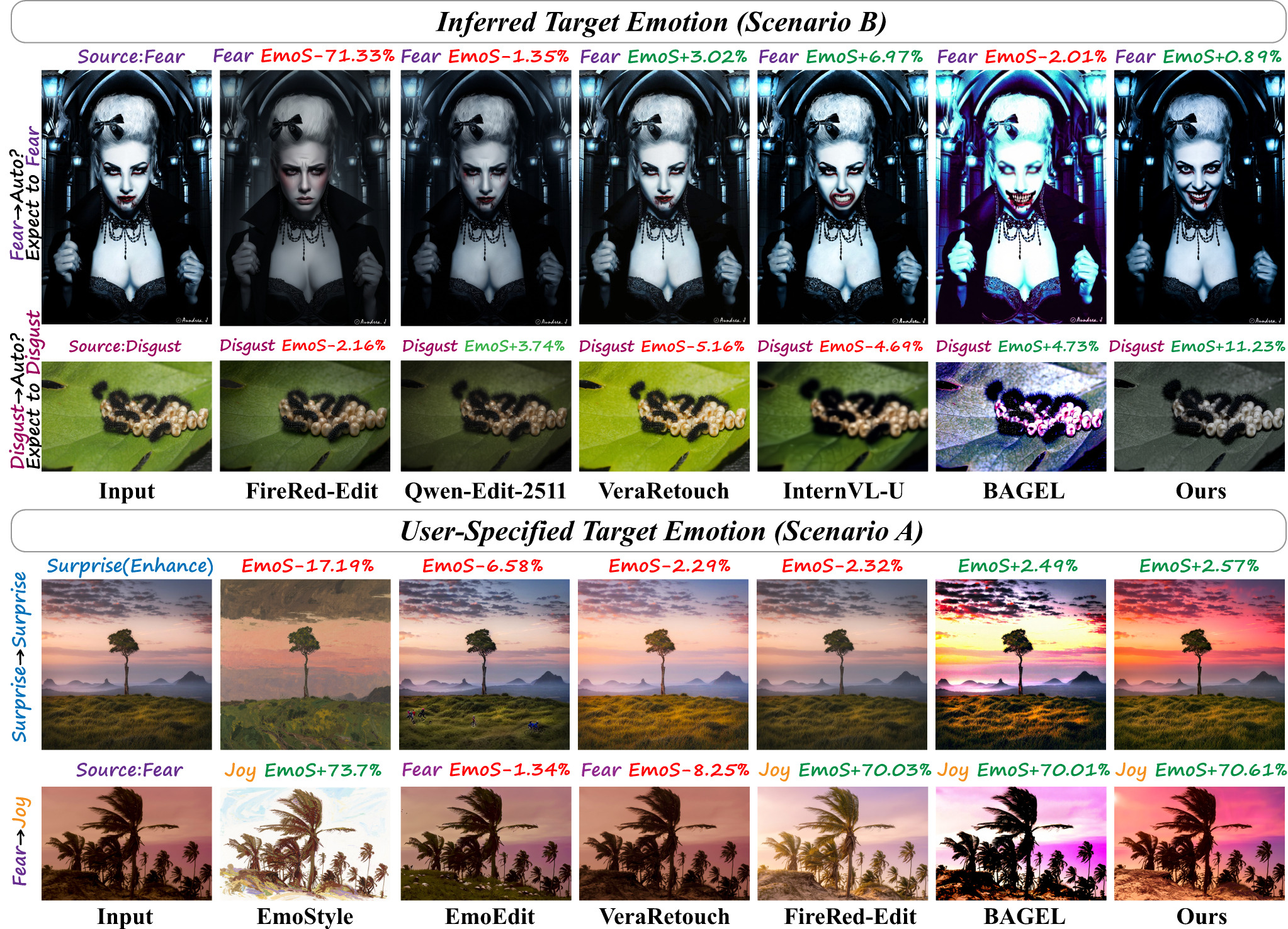}
    \vspace{-10pt}
    \caption{
    \textbf{Qualitative end-to-end comparison.}
    Examples with inferred targets (Scenario B, top) and user-specified targets (Scenario A, bottom).
    Annotations indicate the target/predicted emotion and Emo-S change.
    }
    \vspace{7pt}
    \label{fig:qual_end2end}
\end{figure*}
\begin{figure*}[t]
    \centering
    \includegraphics[width=\textwidth]{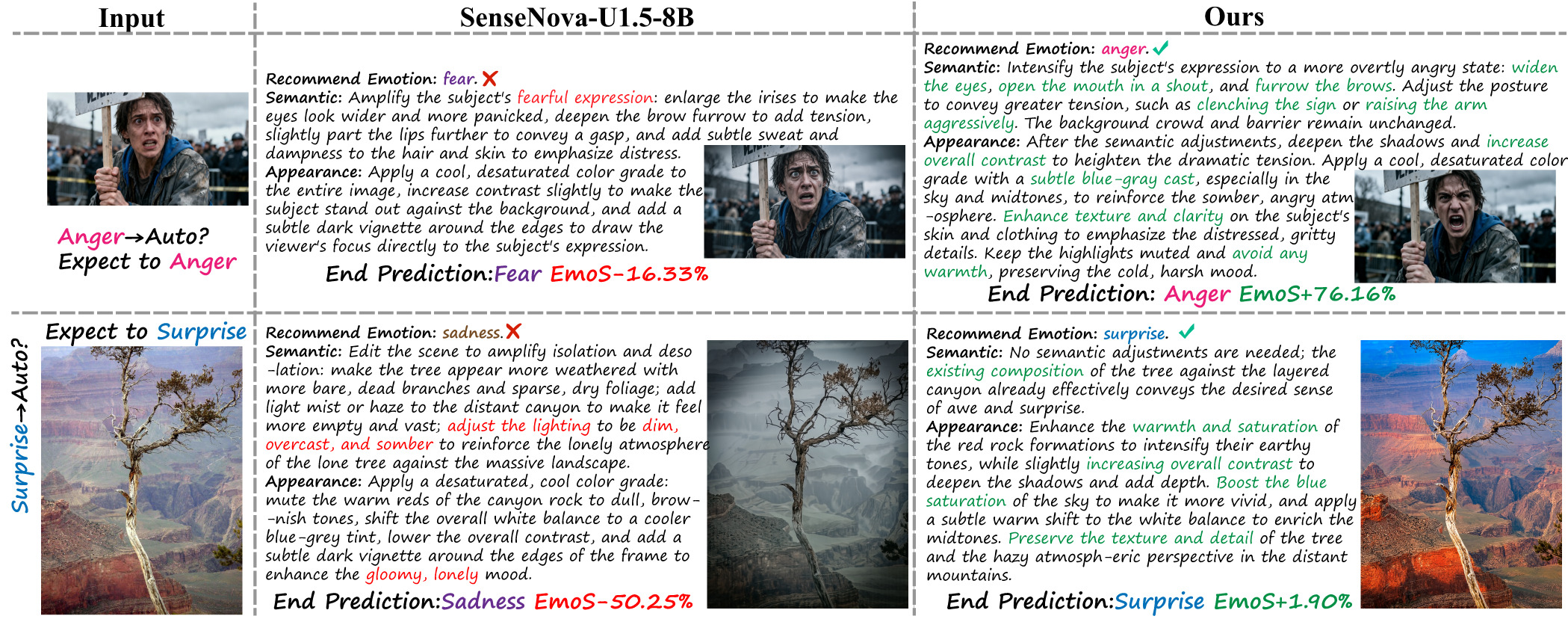}
    \caption{
    \textbf{Qualitative comparison of planning and editing with inferred targets.}
    SenseNova-U1.5-8B and EmoWeave predictions with emotional intent inference and image-grounded instructions.
    $\checkmark/\times$ denote correct/incorrect emotion inference.
    }
    \label{fig:qual_planner}
    \vspace{-15pt}
\end{figure*}
\begin{figure*}[t]
    \centering
    \includegraphics[width=\textwidth]{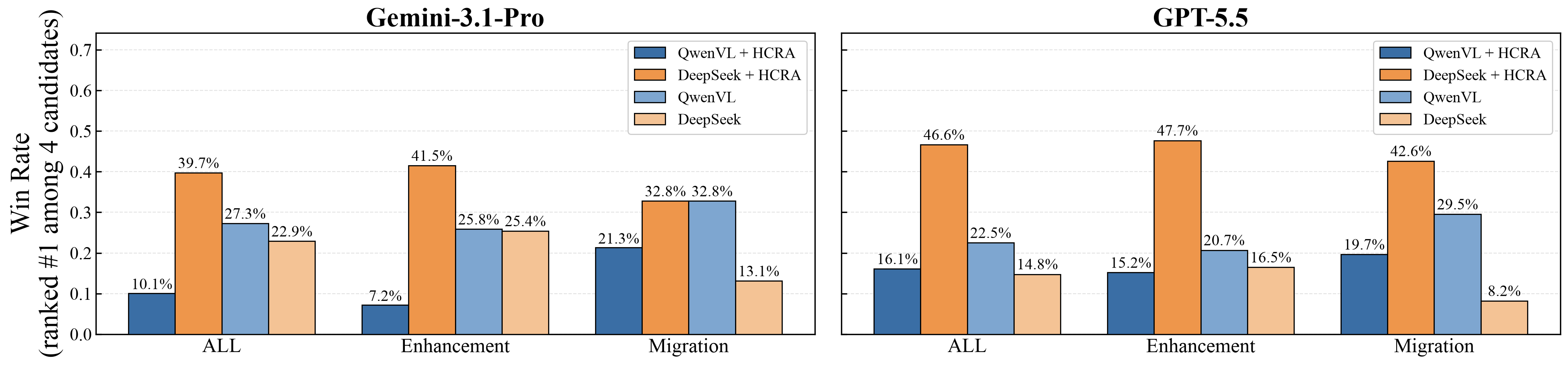}
    \caption{
    \textbf{Ablation of HCRA for emotion-grounded planning supervision.}
    We compare four supervision construction strategies using top-ranked rates among four candidates from two independent judges, Gemini-3.1-Pro and GPT-5.5.
    DeepSeek+HCRA achieves the highest overall top-ranked rate, demonstrating the effectiveness of retrieval-grounded supervision construction.
    }
    \label{fig:egra_winrate}
\end{figure*}
\noindent\textbf{Qualitative Results.}
Fig.~\ref{fig:qual_end2end} shows representative end-to-end comparisons in both scenarios.
Existing methods often struggle to coordinate semantic and appearance edits toward the intended emotion, whereas EmoWeave produces more coherent, image-grounded edits aligned with the target emotion while preserving scene consistency.

\subsection{Planner Evaluation on UAIMBench}\label{subsec_planner_val}
\noindent\textbf{Quantitative Results.}
EmoWeave's planner achieves the best overall planning quality across both scenarios (Tab.~\ref{tab:planner_quality}). Its clearest advantage lies in Executability, substantially outperforming VLM baselines in both scenarios. Although some baselines achieve higher Instruction Coherence in Scenario B, coherent instructions alone are insufficient when the inferred emotional intent is incorrect, as the resulting plan may optimize toward the wrong objective. EmoWeave instead achieves the highest target recommendation accuracy while maintaining grounding and executability, yielding the best overall quality in Scenario B.

\noindent\textbf{Qualitative Results.}
The planning outputs in the lower panel of Fig.~\ref{fig:qual_planner} support the quantitative results. Compared with SenseNova-U1.5-8B, EmoWeave generates more image-grounded and executable instructions, while the baseline often produces generic descriptions. In Scenario B, EmoWeave also infers more appropriate emotional intents with coherent plans, consistent with its higher target recommendation accuracy and planning scores.

\subsection{Ablation Study}\label{subsec_ablation}
\begin{table}[t]
\centering
\caption{
\textbf{Ablation of planner and executor adaptation.}
App.Exe and Sem.Exe denote executor training on appearance and semantic editing pairs; two-pass execution applies the two instructions in separate passes.
}
\label{tab:training_ablation_main}
\vspace{-5pt}
\setlength{\tabcolsep}{3pt}
\renewcommand{\arraystretch}{1}
\small
\resizebox{\columnwidth}{!}{
\begin{tabular}{lcccc}
\toprule
\textbf{Variant}
& \textbf{EmoACC} $\uparrow$
& \textbf{Emo-S} $\uparrow$
& \textbf{Semantic} $\uparrow$
& \textbf{Appearance} $\uparrow$ \\
\midrule
\rowcolor{blue!8}
\textbf{Full Model} & \textbf{0.6500} & \textbf{0.1354} & \textbf{6.5500} & \textbf{6.7600} \\
\midrule
w/o App.Exe Training & 0.6350 & 0.1137 & 6.4700 & 6.5750 \\
w/o Sem.Exe Training & 0.6300 & 0.1027 & 6.4250 & 6.6575 \\
w/o Executor Training & 0.6200 & 0.0901 & 6.4000 & 6.6400 \\
w/o Planner \& Executor Training & 0.6000 & 0.1023 & 6.4000 & 6.5675 \\
Full Model, two-pass execution & 0.6100 & 0.0831 & 6.4950 & 6.6075 \\
\bottomrule
\end{tabular}
}
\end{table}
\noindent\textbf{Emotion-Grounded Planning Supervision.}
We compare four strategies for constructing emotion-grounded planning supervision under two independent judges (Fig.~\ref{fig:egra_winrate}). DeepSeek+HCRA achieves the highest or joint-highest top-ranked rate across judges and task subsets, validating HCRA as an effective supervision strategy. The results also suggest that state-only textual grounding reduces reliance on existing pixel-level cues during affective reasoning.

\noindent\textbf{Training Stage Gains.}
Tab.~\ref{tab:training_ablation_main} evaluates planner and executor adaptation. The full model performs best on all metrics; executor removal degrades each of them, while removing both stages further lowers EmoACC and Appearance, despite a non-monotonic Emo-S trend. Compared with no executor training, training only on semantic edits raises EmoACC and Emo-S but lowers Appearance, and executing the two instructions in two passes instead of one lowers all four metrics, supporting joint execution.

\begin{figure}[t]
    \centering
    \includegraphics[width=\linewidth]{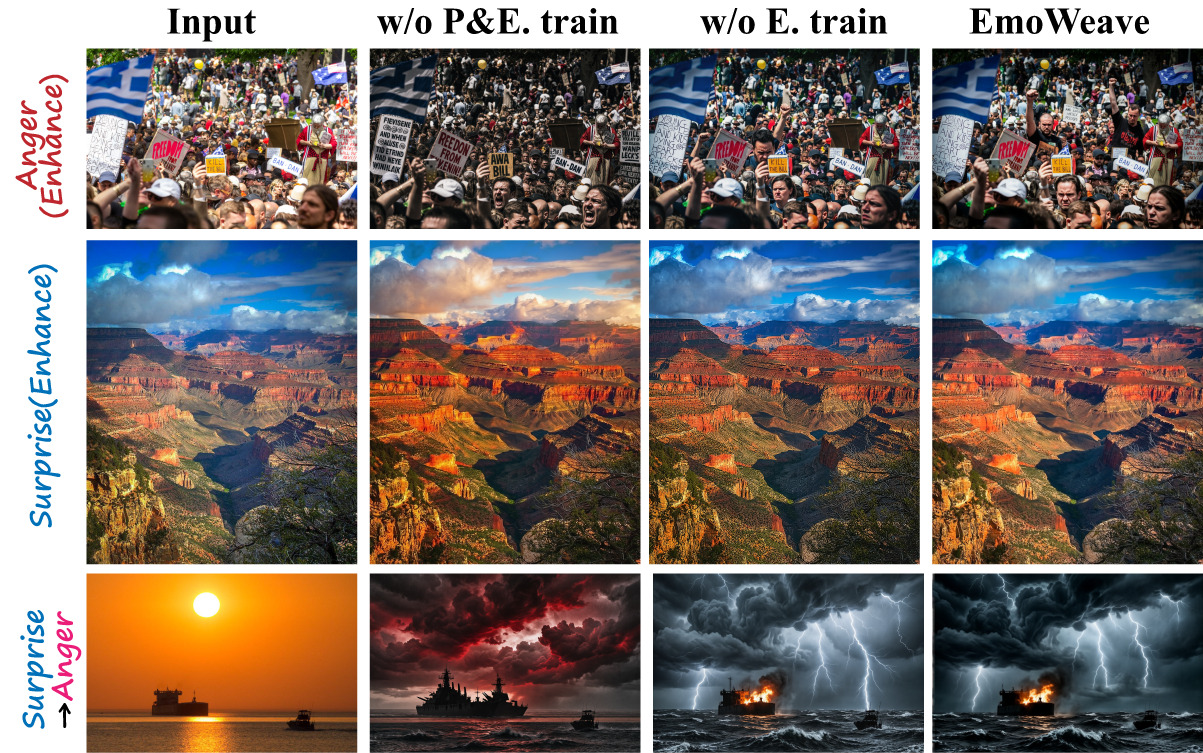}
    \caption{
    \textbf{Qualitative ablation of planner and executor adaptation.}
    Removing executor adaptation, or both adaptation stages, weakens emotional realization, while the full model produces more coherent semantic and appearance changes.
    }
    \label{fig:qual_ablation}
    \vspace{-10pt}
\end{figure}
\noindent\textbf{Qualitative Ablation.}
In Fig.~\ref{fig:qual_ablation}, the variant without executor training produces limited changes, whereas the full model produces coherent semantic and appearance edits.

\section{Conclusion}
\label{sec:conclusion}

We introduced U-AIM, which asks a model to decide which emotion to express and how: it follows a user-specified target or recommends one, coordinates semantic and appearance edits toward it, and models emotion enhancement and migration. HCRA turns emotion knowledge and real editing experience into coordinated supervision, yielding UAIM-14K for training and UAIMBench for evaluating planning and editing under inferred and user-specified targets. Trained in two decoupled stages, EmoWeave outperforms the evaluated baselines in planning quality and end-to-end editing, and ablations confirm the value of HCRA, of adapting both stages, and of joint execution. More broadly, our work shows that emotional expression, rather than perceptual quality alone, can serve as a learnable and measurable goal for image editing. We will release UAIM-14K, UAIMBench, and our code as a common basis for training and comparing AIM methods, and hope they help bring emotional expression to the center of computational photography.

\section*{LLM Usage Statement}
We used Claude Sonnet 5.5 for language refinement and coding, and DeepSeek-V4-Pro to assist with data generation. All conceptualization, experimental design, and result interpretation were conducted exclusively by the authors.\par

{
    \small
    \bibliographystyle{ieeenat_fullname}
    \bibliography{main}

\begin{thebibliography}{41}
\providecommand{\natexlab}[1]{#1}
\providecommand{\url}[1]{\texttt{#1}}
\expandafter\ifx\csname urlstyle\endcsname\relax
  \providecommand{\doi}[1]{doi: #1}\else
  \providecommand{\doi}{doi: \begingroup \urlstyle{rm}\Url}\fi

\bibitem[Bai et~al.(2025)Bai, Cai, Chen, Chen, Chen, Cheng, Deng, Ding, Gao, Ge, Ge, Guo, Huang, Huang, Huang, Hui, Jiang, Li, Li, Li, Li, Lin, Lin, Liu, Liu, Liu, Liu, Liu, Liu, Lu, Luo, Lv, Men, Meng, Ren, Ren, Song, Sun, Tang, Tu, Wan, Wang, Wang, Wang, Wang, Xie, Xu, Xu, Xu, Yang, Yang, Yang, Yang, Yu, Zhang, Zhang, Zhang, Zheng, Zhong, Zhou, Zhou, Zhou, Zhu, and Zhu]{bai2025qwen3vl}
Shuai Bai, Yuxuan Cai, Ruizhe Chen, Keqin Chen, Xionghui Chen, Zesen Cheng, Lianghao Deng, Wei Ding, Chang Gao, Chunjiang Ge, Wenbin Ge, Zhifang Guo, Qidong Huang, Jie Huang, Fei Huang, Binyuan Hui, Shutong Jiang, Zhaohai Li, Mingsheng Li, Mei Li, Kaixin Li, Zicheng Lin, Junyang Lin, Xuejing Liu, Jiawei Liu, Chenglong Liu, Yang Liu, Dayiheng Liu, Shixuan Liu, Dunjie Lu, Ruilin Luo, Chenxu Lv, Rui Men, Lingchen Meng, Xuancheng Ren, Xingzhang Ren, Sibo Song, Yuchong Sun, Jun Tang, Jianhong Tu, Jianqiang Wan, Peng Wang, Pengfei Wang, Qiuyue Wang, Yuxuan Wang, Tianbao Xie, Yiheng Xu, Haiyang Xu, Jin Xu, Zhibo Yang, Mingkun Yang, Jianxin Yang, An Yang, Bowen Yu, Fei Zhang, Hang Zhang, Xi Zhang, Bo Zheng, Humen Zhong, Jingren Zhou, Fan Zhou, Jing Zhou, Yuanzhi Zhu, and Ke Zhu.
\newblock Qwen3-vl technical report.
\newblock \emph{arXiv preprint arXiv:2511.21631}, 2025.

\bibitem[Bychkovsky et~al.(2011)Bychkovsky, Paris, Chan, and Durand]{bychkovsky2011learning}
Vladimir Bychkovsky, Sylvain Paris, Eric Chan, and Fr{\'e}do Durand.
\newblock Learning photographic global tonal adjustment with a database of input/output image pairs.
\newblock In \emph{Proceedings of the IEEE Conference on Computer Vision and Pattern Recognition}, pages 97--104, 2011.

\bibitem[Cao et~al.(2025)Cao, Li, Li, Pu, Zhu, Gao, Luo, Xin, Qin, Zhou, Chen, Zhang, Fu, Qiao, and Liu]{cao2025unipercept}
Shuo Cao, Jiayang Li, Xiaohui Li, Yuandong Pu, Kaiwen Zhu, Yuanting Gao, Siqi Luo, Yi Xin, Qi Qin, Yu Zhou, Xiangyu Chen, Wenlong Zhang, Bin Fu, Yu Qiao, and Yihao Liu.
\newblock Unipercept: Towards unified perceptual-level image understanding across aesthetics, quality, structure, and texture.
\newblock \emph{arXiv preprint arXiv:2512.21675}, 2025.

\bibitem[Chen et~al.(2020)Chen, Xiong, Zheng, and Luo]{chen2020image}
Tianlang Chen, Wei Xiong, Haitian Zheng, and Jiebo Luo.
\newblock Image sentiment transfer.
\newblock In \emph{Proceedings of the 28th ACM International Conference on Multimedia}, 2020.

\bibitem[{DeepSeek-AI}(2026)]{deepseekai2026deepseekv4}
{DeepSeek-AI}.
\newblock Deepseek-v4: Towards highly efficient million-token context intelligence.
\newblock \emph{arXiv preprint arXiv:2606.19348}, 2026.

\bibitem[Deng et~al.(2025)Deng, Zhu, Li, Gou, Li, Wang, Zhong, Yu, Nie, Song, Shi, and Fan]{deng2025bagel}
Chaorui Deng, Deyao Zhu, Kunchang Li, Chenhui Gou, Feng Li, Zeyu Wang, Shu Zhong, Weihao Yu, Xiaonan Nie, Ziang Song, Guang Shi, and Haoqi Fan.
\newblock Emerging properties in unified multimodal pretraining.
\newblock \emph{arXiv preprint arXiv:2505.14683}, 2025.

\bibitem[Diao et~al.(2026)Diao, Wu, Deng, Wang, Bai, Wu, Fan, Ye, Tong, Fan, Li, Wang, Cao, Lin, Yang, Cai, Niu, Zhu, Liu, et~al.]{sensenova2026sensenovau1}
Haiwen Diao, Penghao Wu, Hanming Deng, Jiahao Wang, Shihao Bai, Silei Wu, Weichen Fan, Wenjie Ye, Wenwen Tong, Xiangyu Fan, Yan Li, Yubo Wang, Zhijie Cao, Zhiqian Lin, Zhitao Yang, Zhongang Cai, Yuwei Niu, Yue Zhu, Bo Liu, et~al.
\newblock {SenseNova-U1}: Unifying multimodal understanding and generation with {NEO-unify} architecture.
\newblock \emph{arXiv preprint arXiv:2605.12500}, 2026.

\bibitem[Ekman(1992)]{ekman}
Paul Ekman.
\newblock An argument for basic emotions.
\newblock \emph{Cognition and Emotion}, 6\penalty0 (3--4):\penalty0 169--200, 1992.

\bibitem[Fu et~al.(2026)Fu, Huang, Wu, Jiang, Huo, Li, Song, Ding, Guo, He, Fu, Mao, and Zhang]{fu2026lance}
Fengyi Fu, Mengqi Huang, Shaojin Wu, Yunsheng Jiang, Yufei Huo, Hao Li, Yinghang Song, Fei Ding, Jianzhu Guo, Qian He, Zheren Fu, Zhendong Mao, and Yongdong Zhang.
\newblock Lance: Unified multimodal modeling by multi-task synergy.
\newblock \emph{arXiv preprint arXiv:2605.18678}, 2026.

\bibitem[Fu et~al.(2022)Fu, Wang, and Wang]{fu2022language}
Tsu-Jui Fu, Xin~Eric Wang, and William~Yang Wang.
\newblock Language-driven artistic style transfer.
\newblock In \emph{European conference on computer vision}, pages 717--734. Springer, 2022.

\bibitem[Gao et~al.(2026)Gao, Jia, Xing, Sun, Duan, Zhai, and Min]{gao2026eemo}
Lancheng Gao, Ziheng Jia, Zixuan Xing, Wei Sun, Huiyu Duan, Guangtao Zhai, and Xiongkuo Min.
\newblock Eemo-logic: A unified dataset and multi-stage framework for comprehensive image-evoked emotion assessment.
\newblock \emph{arXiv preprint arXiv:2602.01173}, 2026.

\bibitem[Gharbi et~al.(2017)Gharbi, Chen, Barron, Hasinoff, and Durand]{gharbi2017deep}
Micha{\"e}l Gharbi, Jiawen Chen, Jonathan~T. Barron, Samuel~W. Hasinoff, and Fr{\'e}do Durand.
\newblock Deep bilateral learning for real-time image enhancement.
\newblock \emph{ACM Transactions on Graphics}, 36\penalty0 (4):\penalty0 118, 2017.

\bibitem[{Google DeepMind}(2026)]{googledeepmind2026gemini31pro}
{Google DeepMind}.
\newblock Gemini 3.1 pro model card, 2026.
\newblock Model Card.

\bibitem[Guo et~al.(2026{\natexlab{a}})Guo, Hong, Chen, She, Ye, Chang, Zhang, and Mao]{guo2026emoverse}
Yijie Guo, Dexiang Hong, Weidong Chen, Zihan She, Cheng Ye, Xiaojun Chang, Yongdong Zhang, and Zhendong Mao.
\newblock Emoverse: A mllms-driven emotion representation dataset for interpretable visual emotion analysis.
\newblock \emph{IEEE Transactions on Affective Computing}, 2026{\natexlab{a}}.

\bibitem[Guo et~al.(2026{\natexlab{b}})Guo, Lyu, Tang, Zhou, Wang, Chen, Zou, and Fan]{guo2026veraretouch}
Yihong Guo, Youwei Lyu, Jiajun Tang, Yizhuo Zhou, Hongliang Wang, Jinwei Chen, Changqing Zou, and Qingnan Fan.
\newblock Veraretouch: A lightweight fully differentiable framework for multi-task reasoning photo retouching.
\newblock \emph{arXiv preprint arXiv:2604.27375}, 2026{\natexlab{b}}.

\bibitem[Johnson et~al.(2021)Johnson, Douze, and J{\'e}gou]{FAISS}
Jeff Johnson, Matthijs Douze, and Herv{\'e} J{\'e}gou.
\newblock Billion-scale similarity search with {GPUs}.
\newblock \emph{IEEE Transactions on Big Data}, 7\penalty0 (3):\penalty0 535--547, 2021.

\bibitem[Kagaya et~al.(2024)Kagaya, Yuan, Lou, Karlekar, Pranata, Kinose, Oguri, Wick, and You]{rap}
Tomoyuki Kagaya, Thong~Jing Yuan, Yuxuan Lou, Jayashree Karlekar, Sugiri Pranata, Akira Kinose, Koki Oguri, Felix Wick, and Yang You.
\newblock Rap: Retrieval-augmented planning with contextual memory for multimodal llm agents.
\newblock \emph{arXiv preprint arXiv:2402.03610}, 2024.

\bibitem[Liang et~al.(2021)Liang, Zeng, Cui, Xie, and Zhang]{liang2021ppr10k}
Jie Liang, Hui Zeng, Miaomiao Cui, Xuansong Xie, and Lei Zhang.
\newblock Ppr10k: A large-scale portrait photo retouching dataset with human-region mask and group-level consistency.
\newblock In \emph{Proceedings of the IEEE/CVF Conference on Computer Vision and Pattern Recognition}, pages 653--661, 2021.

\bibitem[Lin et~al.(2025)Lin, Zhang, Ong, and Zhang]{lin2025make}
Qing Lin, Jingfeng Zhang, Yew-Soon Ong, and Mengmi Zhang.
\newblock Make me happier: Evoking emotions through image diffusion models.
\newblock In \emph{Proceedings of the IEEE/CVF International Conference on Computer Vision}, pages 16367--16376, 2025.

\bibitem[Liu et~al.(2018)Liu, Jiang, Pei, and Liu]{liu2018emotional}
Da Liu, Yaxi Jiang, Min Pei, and Shiguang Liu.
\newblock Emotional image color transfer via deep learning.
\newblock \emph{Pattern Recognition Letters}, 110:\penalty0 16--22, 2018.

\bibitem[Luo et~al.(2026)Luo, Gu, Wang, and Lu]{luo2026llm}
Jiamin Luo, Xuqian Gu, Jingjing Wang, and Jiahong Lu.
\newblock Towards {LLM}-centric affective visual customization via efficient and precise emotion manipulating.
\newblock In \emph{Proceedings of the ACM Web Conference 2026}. ACM, 2026.

\bibitem[Mao et~al.(2026)Mao, Hu, She, Gao, Chen, and Jin]{mao2026emoagent}
Qi Mao, Haobo Hu, Yujie She, Difei Gao, Haokun Chen, and Libiao Jin.
\newblock Emoagent: A multi-agent framework for diverse affective image manipulation.
\newblock \emph{IEEE Transactions on Affective Computing}, 17\penalty0 (2):\penalty0 1618--1635, 2026.

\bibitem[{OpenAI}(2026)]{openai2026gpt55}
{OpenAI}.
\newblock Gpt-5.5 system card, 2026.
\newblock System Card.

\bibitem[Peng et~al.(2015)Peng, Chen, Sadovnik, and Gallagher]{peng2015mixed}
Kuan-Chuan Peng, Tsuhan Chen, Amir Sadovnik, and Andrew~C. Gallagher.
\newblock A mixed bag of emotions: Model, predict, and transfer emotion distributions.
\newblock In \emph{Proceedings of the IEEE Conference on Computer Vision and Pattern Recognition}, pages 860--868, 2015.

\bibitem[{Qwen Team}(2026)]{qwen2026qwen37plus}
{Qwen Team}.
\newblock {Qwen3.7-Plus}: Multimodal agent intelligence, 2026.
\newblock Technical Blog.

\bibitem[Rajan et~al.(2026)Rajan, Singh, and Lee]{planstopixels}
Anirudh~Sundara Rajan, Krishna~Kumar Singh, and Yong~Jae Lee.
\newblock From plans to pixels: Learning to plan and orchestrate for open-ended image editing.
\newblock \emph{arXiv preprint arXiv:2605.15181}, 2026.

\bibitem[{Super Intelligence Team} et~al.(2026){Super Intelligence Team}, Qiao, Hui, Li, Wang, Song, Zhang, Li, Xiang, Wang, Sun, Zhu, Tang, Hu, Chen, Huang, Duan, Chen, and Guo]{fireredimageedit2026}
{Super Intelligence Team}, Changhao Qiao, Chao Hui, Chen Li, Cunzheng Wang, Dejia Song, Jiale Zhang, Jing Li, Qiang Xiang, Runqi Wang, Shuang Sun, Wei Zhu, Xu Tang, Yao Hu, Yibo Chen, Yuhao Huang, Yuxuan Duan, Zhiyi Chen, and Ziyuan Guo.
\newblock Firered-image-edit-1.0 technical report.
\newblock \emph{arXiv preprint arXiv:2602.13344}, 2026.

\bibitem[Tian et~al.(2026)Tian, Yang, Chen, Cui, Wang, Duan, Yin, Chen, Yang, Liu, Zhu, Fan, Gu, Wang, Wei, Yin, Yang, Zhong, Qin, Xin, Fu, Liu, Ge, Guo, Luo, Li, Qiao, Chen, and Zhang]{tian2026internvlu}
Changyao Tian, Danni Yang, Guanzhou Chen, Erfei Cui, Zhaokai Wang, Yuchen Duan, Penghao Yin, Sitao Chen, Ganlin Yang, Mingxin Liu, Zirun Zhu, Ziqian Fan, Leyao Gu, Haomin Wang, Qi Wei, Jinhui Yin, Xue Yang, Zhihang Zhong, Qi Qin, Yi Xin, Bin Fu, Yihao Liu, Jiaye Ge, Qipeng Guo, Gen Luo, Hongsheng Li, Yu Qiao, Kai Chen, and Hongjie Zhang.
\newblock Internvl-u: Democratizing unified multimodal models for understanding, reasoning, generation and editing.
\newblock \emph{arXiv preprint arXiv:2603.09877}, 2026.

\bibitem[Wang et~al.(2025{\natexlab{a}})Wang, Gao, Gu, Pu, Cui, Wei, Liu, Jing, Ye, Shao, Wang, Chen, Zhang, Yang, Wang, Wei, Yin, Li, Cui, Chen, Ding, Tian, Wu, Xie, Li, Yang, Duan, Wang, Li, Zhao, Duan, Deng, Fu, He, Wang, He, Shi, He, Xiong, Lv, Wu, Shao, Zhang, Deng, Qi, Ge, Guo, Zhang, Ouyang, Wang, Dou, Zhu, Lu, Lin, Dai, Zhou, Su, Chen, Qiao, Wang, and Luo]{wang2025internvl35}
Weiyun Wang, Zhangwei Gao, Lixin Gu, Hengjun Pu, Long Cui, Xingguang Wei, Zhaoyang Liu, Linglin Jing, Shenglong Ye, Jie Shao, Zhaokai Wang, Zhe Chen, Hongjie Zhang, Ganlin Yang, Haomin Wang, Qi Wei, Jinhui Yin, Wenhao Li, Erfei Cui, Guanzhou Chen, Zichen Ding, Changyao Tian, Zhenyu Wu, Jingjing Xie, Zehao Li, Bowen Yang, Yuchen Duan, Xuehui Wang, Songze Li, Xiangyu Zhao, Haodong Duan, Nianchen Deng, Bin Fu, Yinan He, Yi Wang, Conghui He, Botian Shi, Junjun He, Yingtong Xiong, Han Lv, Lijun Wu, Wenqi Shao, Kaipeng Zhang, Huipeng Deng, Biqing Qi, Jiaye Ge, Qipeng Guo, Wenwei Zhang, Wanli Ouyang, Limin Wang, Min Dou, Xizhou Zhu, Tong Lu, Dahua Lin, Jifeng Dai, Bowen Zhou, Weijie Su, Kai Chen, Yu Qiao, Wenhai Wang, and Gen Luo.
\newblock Internvl3.5: Advancing open-source multimodal models in versatility, reasoning, and efficiency.
\newblock \emph{arXiv preprint arXiv:2508.18265}, 2025{\natexlab{a}}.

\bibitem[Wang et~al.(2013)Wang, Jia, and Cai]{wang2013affective}
Xiaohui Wang, Jia Jia, and Lianhong Cai.
\newblock Affective image adjustment with a single word.
\newblock \emph{The Visual Computer}, 29\penalty0 (11):\penalty0 1121--1133, 2013.

\bibitem[Wang et~al.(2025{\natexlab{b}})Wang, Zhu, Lee, and Fan]{navrag}
Zihan Wang, Yaohui Zhu, Gim~Hee Lee, and Yachun Fan.
\newblock Navrag: Generating user demand instructions for embodied navigation through retrieval-augmented llm.
\newblock \emph{arXiv preprint arXiv:2502.11142}, 2025{\natexlab{b}}.

\bibitem[Weng et~al.(2023)Weng, Zhang, Chang, Wang, Li, and Shi]{weng2023affective}
Shuchen Weng, Peixuan Zhang, Zheng Chang, Xinlong Wang, Si Li, and Boxin Shi.
\newblock Affective image filter: Reflecting emotions from text to images.
\newblock In \emph{2023 IEEE/CVF International Conference on Computer Vision (ICCV)}, pages 10776--10785. IEEE, 2023.

\bibitem[Wu et~al.(2025)Wu, Li, Zhou, Lin, Gao, Yan, Yin, Bai, Xu, Chen, Chen, Tang, Zhang, Wang, Yang, Yu, Cheng, Liu, Li, Zhang, Meng, Wei, Ni, Chen, Cao, Peng, Qu, Wu, Wang, Yu, Wen, Feng, Xu, Wang, Zhang, Zhu, Wu, Cai, and Liu]{qwenimageedit2025}
Chenfei Wu, Jiahao Li, Jingren Zhou, Junyang Lin, Kaiyuan Gao, Kun Yan, Sheng-ming Yin, Shuai Bai, Xiao Xu, Yilei Chen, Yuxiang Chen, Zecheng Tang, Zekai Zhang, Zhengyi Wang, An Yang, Bowen Yu, Chen Cheng, Dayiheng Liu, Deqing Li, Hang Zhang, Hao Meng, Hu Wei, Jingyuan Ni, Kai Chen, Kuan Cao, Liang Peng, Lin Qu, Minggang Wu, Peng Wang, Shuting Yu, Tingkun Wen, Wensen Feng, Xiaoxiao Xu, Yi Wang, Yichang Zhang, Yongqiang Zhu, Yujia Wu, Yuxuan Cai, and Zenan Liu.
\newblock {Qwen-Image} technical report.
\newblock \emph{arXiv preprint arXiv:2508.02324}, 2025.

\bibitem[Xie et~al.(2025)Xie, Yang, and Shou]{xie2025showo2}
Jinheng Xie, Zhenheng Yang, and Mike~Zheng Shou.
\newblock Show-o2: Improved native unified multimodal models.
\newblock \emph{arXiv preprint arXiv:2506.15564}, 2025.

\bibitem[Yang et~al.(2023)Yang, Huang, Ding, Lischinski, Cohen-Or, and Huang]{yang2023emoset}
Jingyuan Yang, Qirui Huang, Tingting Ding, Dani Lischinski, Danny Cohen-Or, and Hui Huang.
\newblock Emoset: A large-scale visual emotion dataset with rich attributes.
\newblock In \emph{Proceedings of the IEEE/CVF International Conference on Computer Vision}, pages 20383--20394, 2023.

\bibitem[Yang et~al.(2024)Yang, Feng, and Huang]{yang2024emogen}
Jingyuan Yang, Jiawei Feng, and Hui Huang.
\newblock Emogen: Emotional image content generation with text-to-image diffusion models.
\newblock In \emph{Proceedings of the IEEE/CVF Conference on Computer Vision and Pattern Recognition}, pages 6358--6368, 2024.

\bibitem[Yang et~al.(2025)Yang, Feng, Luo, Lischinski, Cohen-Or, and Huang]{yang2025emoedit}
Jingyuan Yang, Jiawei Feng, Weibin Luo, Dani Lischinski, Daniel Cohen-Or, and Hui Huang.
\newblock Emoedit: Evoking emotions through image manipulation.
\newblock In \emph{Proceedings of the IEEE/CVF Conference on Computer Vision and Pattern Recognition}, pages 24690--24699, 2025.

\bibitem[Yang et~al.(2026)Yang, Bai, and Huang]{yang2026emostyle}
Jingyuan Yang, Zihuan Bai, and Hui Huang.
\newblock Emostyle: Emotion-driven image stylization.
\newblock In \emph{Proceedings of the IEEE/CVF Conference on Computer Vision and Pattern Recognition}, pages 594--603, 2026.

\bibitem[Yeh et~al.(2025)Yeh, Wang, Zhao, Zhang, Li, Ma, and Singh]{xplanner}
Chun-Hsiao Yeh, Yilin Wang, Nanxuan Zhao, Richard Zhang, Yuheng Li, Yi Ma, and Krishna~Kumar Singh.
\newblock Beyond simple edits: X-planner for complex instruction-based image editing.
\newblock \emph{arXiv preprint arXiv:2507.05259}, 2025.

\bibitem[Zeng et~al.(2022)Zeng, Cai, Li, Cao, and Zhang]{zeng2022learning}
Hui Zeng, Jianrui Cai, Lida Li, Zisheng Cao, and Lei Zhang.
\newblock Learning image-adaptive 3d lookup tables for high performance photo enhancement in real-time.
\newblock \emph{IEEE Transactions on Pattern Analysis and Machine Intelligence}, 44\penalty0 (4):\penalty0 2058--2073, 2022.

\bibitem[Zhang et~al.(2026)Zhang, Weng, Zhu, Tang, Jia, Li, and Shi]{zhang2026affective}
Peixuan Zhang, Shuchen Weng, Chengxuan Zhu, Binghao Tang, Zijian Jia, Si Li, and Boxin Shi.
\newblock Affective image editing: Shaping emotional factors via text descriptions.
\newblock \emph{International Journal of Computer Vision}, 134\penalty0 (1):\penalty0 16, 2026.

\end{thebibliography}
}

\clearpage
\appendix
\setcounter{dbltopnumber}{3}
\section*{Appendix}

This appendix describes UAIM-14K data construction and
UAIMBench (\S\ref{app:data}), implementation details
(\S\ref{app:implementation}), and the evaluation protocol
(\S\ref{app:evaluation}).
It closes with limitations
(\S\ref{sec:limitations}).

\section{Data Construction and Benchmark Details}
\label{app:data}

\subsection{Data Sources and Statistics}
\label{app:data_statistics}

\begin{figure*}[t]
    \centering
    \includegraphics[width=0.9\linewidth,height=0.85\textheight,keepaspectratio]{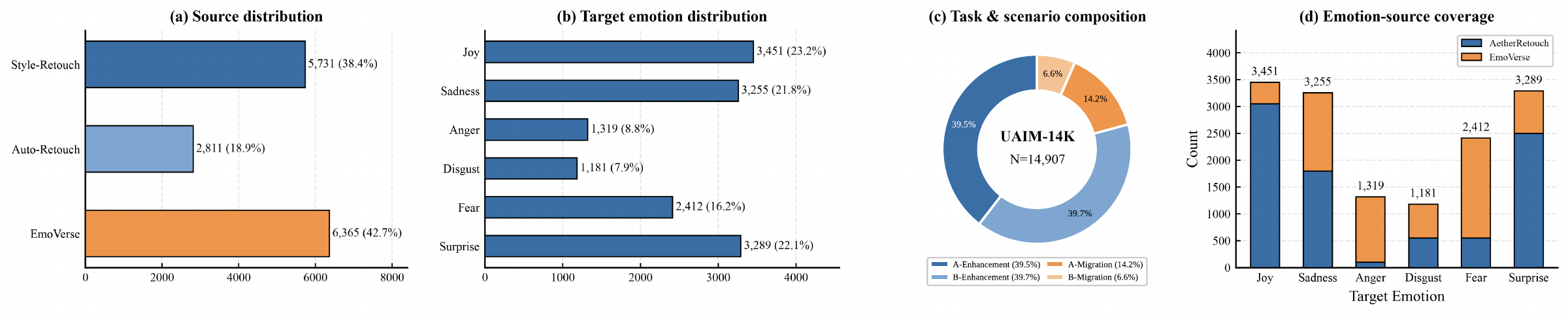}
    \caption{
    Statistics of UAIM-14K.
    (a) Source composition.
    (b) Coverage of the six target emotions.
    (c) Composition across task types and scenarios.
    (d) Per-source contribution to emotional coverage.
    }
    \label{fig:dataset_statistics}
\end{figure*}

UAIM-14K combines appearance-editing supervision from AetherRetouch
with emotion-grounded B-A-S annotations from EmoVerse
(Fig.~\ref{fig:dataset_statistics}).
AetherRetouch provides preset-based Style-Retouch pairs verified
against editing parameters and professionally graded Auto-Retouch
pairs with instructions VLM-translated from difference-derived
pseudo-parameters.

EmoVerse supplements emotions sparse in retouching data, particularly
anger and disgust. Its labels are aligned to Ekman's six emotions
by merging amusement, contentment, and excitement into joy and
mapping awe to surprise, with the remaining categories unchanged.
The retrieval libraries are class-balanced separately, by clustering
majority classes and broad-match expansion of minority classes
without synthetic oversampling (\S\ref{app:retrieval_database});
this is distinct from the source-pool calibration described next.

\paragraph{Emotion distribution calibration.}
Following \S\ref{subsubsec_distribution}, we calibrate the source pool by quotas
while retaining all original samples, rather than by class-balanced
random sampling (Tab.~\ref{tab:source_calibration}).
All original AetherRetouch pairs are kept without down-sampling
(6{,}534 enhancement and 1{,}737 migration).
For each target emotion, the quota aims at an 80:20 split between
enhancement ($e_0=e^*$) and migration ($e_0\neq e^*$), and the
gaps are filled in two ways.
Enhancement supplements are sampled from EmoVerse images whose
mapped label equals the target.
Migration supplements take non-neutral sources from the EmoVerse
pools of the other emotions and neutral sources from an archive of
AetherRetouch pairs whose source and edit are both neutral;
for each target, the shares of source emotions mix a uniform prior
(weight 0.8) with the source distribution of the original migration
pairs (weight 0.2) and are rounded by the largest-remainder method.
Joy needs no enhancement supplement, since its quota is set by its
2{,}781 original enhancement pairs; disgust keeps all 393 original
migration pairs, which exceed its 20\% share, and receives no
migration supplement.

Of the 15{,}001 planned records, 14{,}952 enter the HCRA pipeline
and 14{,}907 are retained (\S\ref{app:instruction_generation}):
11{,}813 enhancement (79.2\%) and 3{,}094 migration (20.8\%)
records, drawn from the original AetherRetouch pool (8{,}235),
its neutral archive (307), and EmoVerse (6{,}365).
In terms of Eq.~\eqref{eq:calibrated_source_pool}, the EmoVerse supplements form
$\mathcal{S}_e$, and the archived neutral sources belong to
$\mathcal{S}_a^0$.
Fig.~\ref{fig:transition_matrix} shows the resulting source--target matrix.

\paragraph{Scenario assignment.}
Enhancement samples are approximately evenly assigned to Scenarios A
and B, while non-neutral-source migration samples are assigned to
Scenario A and neutral-source migration samples to Scenario B.
In Scenario B, the reference target is thus the source emotion for
enhancement, the emotion conveyed by the professional edit for
neutral-source pairs from the original AetherRetouch pool, and the
quota-assigned emotion for the 307 archived neutral sources.

\paragraph{Source-image overlap.}
UAIM-14K and the executor training set contain 12{,}393 and
13{,}381 unique source images, respectively, with 8{,}217 shared
images. The difference between records and unique images results from multiple edits associated with the same source image. This overlap primarily reflects semantic-editing pairs
constructed from UAIM-14K, while appearance-editing pairs are
drawn from the broader AetherRetouch corpus
(\S\ref{app:training}).

\begin{table}[t]
\centering
\caption{Source-pool calibration by target emotion.
Original: AetherRetouch pairs, all retained.
Added: supplements from EmoVerse and, for neutral-source migration,
from the archived neutral AetherRetouch pairs.
Quota: planned total. Final: records retained in UAIM-14K.}
\label{tab:source_calibration}
\small
\setlength{\tabcolsep}{3.5pt}
\begin{tabular}{@{}lrrrrrr@{}}
\toprule
& \multicolumn{2}{c}{\textbf{Original}} & \multicolumn{2}{c}{\textbf{Added}} & & \\
\cmidrule(lr){2-3}\cmidrule(lr){4-5}
\textbf{Target} & \textbf{Enh.} & \textbf{Mig.} & \textbf{Enh.} & \textbf{Mig.} & \textbf{Quota} & \textbf{Final} \\
\midrule
Joy      & 2{,}781 & 187     & 0       & 508     & 3{,}476  & 3{,}451 \\
Sadness  & 1{,}175 & 602     & 1{,}465 & 58      & 3{,}300  & 3{,}255 \\
Surprise & 2{,}099 & 349     & 541     & 311     & 3{,}300  & 3{,}289 \\
Fear     & 307     & 178     & 1{,}629 & 306     & 2{,}420  & 2{,}412 \\
Anger    & 27      & 28      & 1{,}029 & 236     & 1{,}320  & 1{,}319 \\
Disgust  & 145     & 393     & 647     & 0       & 1{,}185  & 1{,}181 \\
\midrule
Total    & 6{,}534 & 1{,}737 & 5{,}311 & 1{,}419 & 15{,}001 & 14{,}907 \\
\bottomrule
\end{tabular}
\end{table}

\subsection{HCRA Construction Pipeline}
\label{app:egra_pipeline}
\paragraph{Overview.}
HCRA constructs offline planning supervision by generating
\emph{directional} instructions from textual image states and
retrieved evidence, while leaving edit \emph{magnitude} to the
image-conditioned operator. This supports one-shot planning while
allowing execution to adapt to intermediate image changes.

The pipeline comprises four steps:
(1) \textbf{state extraction}, completing semantic and
appearance representations for each image;
(2) \textbf{unified retrieval}, querying $B_s$ and $B_a$
by target emotion and state similarity;
(3) \textbf{instruction generation}, jointly producing
$\{e^*,u_s,u_a\}$ from textual states and retrieved evidence;
and (4) \textbf{verification}, retaining samples that pass
all four image-conditioned audit checks.
Library construction is detailed in
\S\ref{app:retrieval_database}, and retrieval, generation,
and verification in \S\ref{app:instruction_generation}.

\subsubsection{Heterogeneous Library Construction}
\label{app:retrieval_database}

\paragraph{Appearance library $B_a$.}
$B_a$ combines two confidence tiers from AetherRetouch-1M+.
Tier L1 contains preset-based Style-Retouch pairs verified
against the associated parameters $\theta$, retaining their
original instructions and all valid presets per input image.
Tier L2 contains professionally graded Auto-Retouch pairs
without native instructions: difference-derived pseudo-parameters
$\hat\theta$ are VLM-translated into instructions $u_a$,
which are checked against $\hat\theta$ before inclusion.
Each entry is stored as $(I,Z_a,e_0,e^*,u_a,I^*)$,
with $e_0=\mathrm{VER}(I)$ and $e^*=\mathrm{VER}(I^*)$,
where $\mathrm{VER}$ denotes EEmo-Logic~\citep{gao2026eemo}.

The raw distribution is dominated by joy (66\%) and neutral
(15\%), with sparse anger and disgust coverage. Neutral-target entries are excluded from the six-emotion
retrieval pool.
We bucket entries by $e^*$ and balance each class separately;
this library-level balancing is independent of the source-pool
calibration in \S\ref{app:data_statistics}.
Joy is compressed using MiniBatch K-Means ($K=2{,}968$) on
\texttt{scene\_brief} embeddings to preserve scene diversity
within the emotion class.
Each cluster retains its highest-confidence L1 representative,
or its medoid if only L2 entries are available.
Sadness, surprise, and fear are retained unchanged.
Broadened dominant-$\cup$-ranking matching expands anger
from 38 to 55 entries (38 strict + 17 broad) and disgust
from 244 to 538 entries (244 strict + 294 broad), with
broad-matched entries retained directly in the bucket rather
than as a separate larger candidate pool.
These matches are tagged \texttt{match\_type=broad} as
per-entry metadata, distinguishing them from \texttt{strict}
matches for downstream re-ranking discount.
Together, these steps reduce the largest-to-smallest class
ratio from approximately $435\times$ (joy vs.\ anger) to
$54\times$ (joy vs.\ anger) without oversampling.
\begin{figure*}[t]
    \centering
    \includegraphics[width=0.9\linewidth,height=0.85\textheight,keepaspectratio]{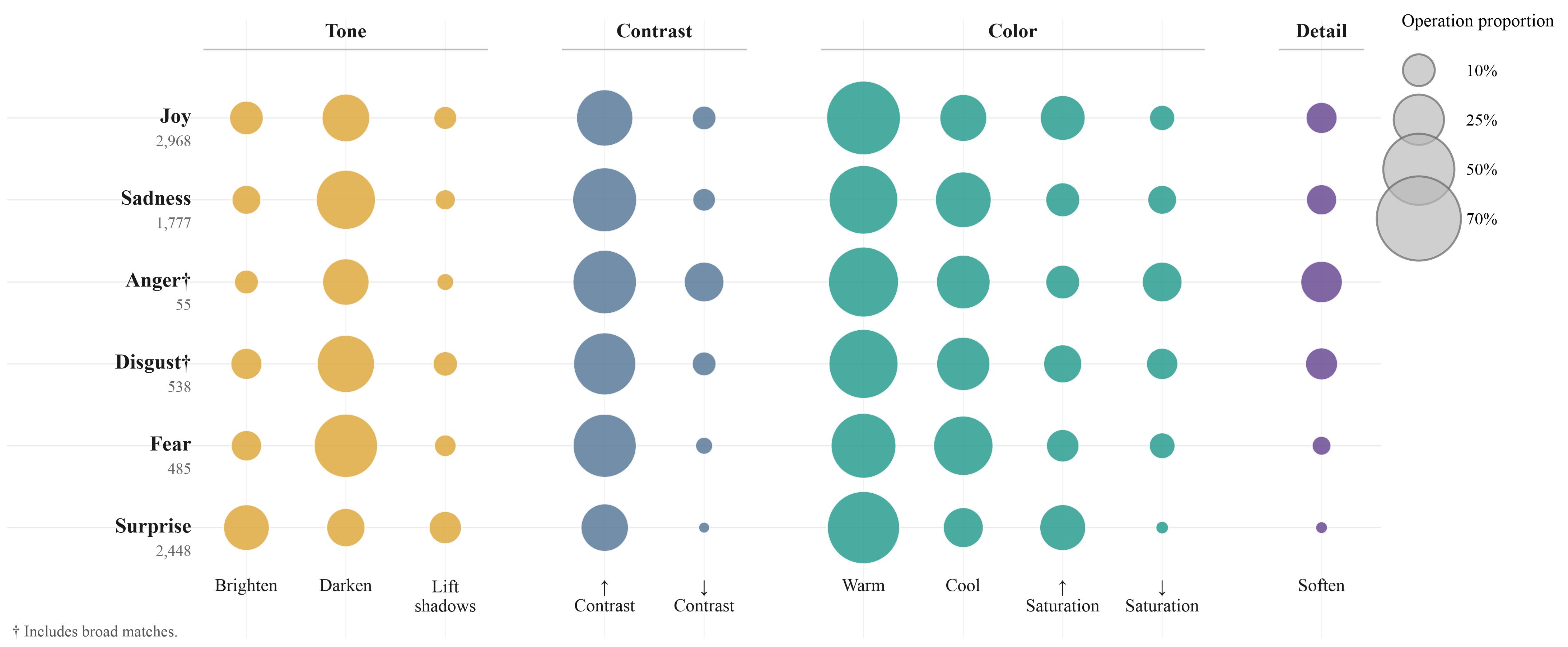}
    \caption{
    Distribution of appearance-editing operation types across the six
    target emotions in $B_a$ after category balancing. Bubble size
    indicates the proportion of retained entries containing each
    operation (Tone: Brighten/Darken/Lift Shadows; Contrast:
    increase/decrease; Color: Warm/Cool/increase/decrease Saturation;
    Detail: Soften). Sample counts per emotion are shown below each
    label; \textdagger\ indicates broad-match-expanded classes.
    }
    \label{fig:ba_operation_diversity}
\end{figure*}
Figure~\ref{fig:ba_operation_diversity} visualizes operation-type
diversity within $B_a$ after balancing. Operation composition varies
systematically by emotion rather than collapsing to a single
dominant technique: \textit{sadness}, \textit{fear}, and
\textit{disgust} skew heavily toward Darken and increased Contrast,
\textit{surprise} skews toward Brighten and Warm color shifts, and
\textit{anger} shows a comparatively balanced distribution between
increasing and decreasing Contrast rather than favoring one
direction as the other five emotions do. This operation-level
diversity, preserved even for the broad-match-expanded anger and
disgust buckets, supports our category-balancing strategy
(\S\ref{app:retrieval_database}) as retaining varied editing
evidence rather than converging on templated single-operation
entries per class.

\paragraph{Semantic library $B_s$.}
$B_s$ is built from EmoVerse's 234{,}191 Background-Attribute-Subject
(B-A-S) triplets with emotion labels and semantic descriptions,
using the Mikels-to-Ekman mapping described above.
Amusement, contentment, and excitement are pooled into joy before
clustering to avoid overrepresenting this class.
Awe maps to surprise based on its expectation-violation component,
while excitement remains grouped with joy.
Across all six target emotions, B-A-S text is embedded and clustered
within each class, retaining the highest-intensity original record
per cluster to obtain approximately 300 representatives per emotion.
Unlike $B_a$, $B_s$ provides textual semantic evidence without
paired edited images.
\begin{figure*}[t]
    \centering
    \includegraphics[width=\linewidth,height=0.85\textheight,keepaspectratio]{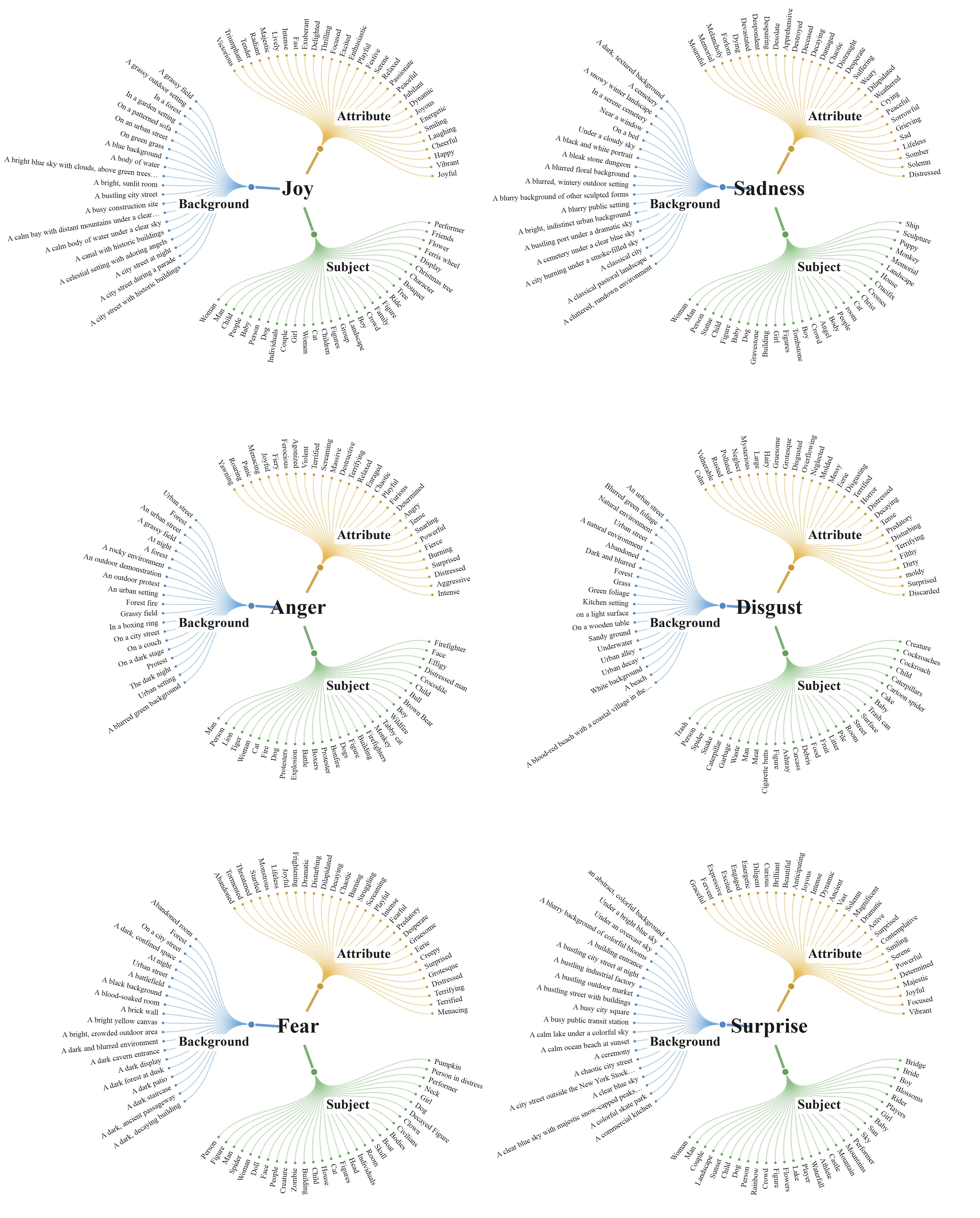}
    \caption{
    Representative Background/Attribute/Subject (B-A-S) vocabulary in
    $B_s$ for each of the six target emotions, visualized as radial
    trees rooted at the emotion label.
    }
    \label{fig:bs_bas_diversity}
    \vspace{-10pt}
\end{figure*}
Figure~\ref{fig:bs_bas_diversity} visualizes representative B-A-S
vocabulary per emotion after alignment and clustering. Each field
captures a distinct axis of variation: Background spans concrete
settings (e.g., \textit{a grassy field}, \textit{a bustling city
street} for joy; \textit{a dark, decaying building}, \textit{a
blood-soaked room} for fear), Attribute captures emotion-congruent
descriptors at varying intensity (e.g., \textit{peaceful} through
\textit{joyful} for joy; \textit{despairing} through
\textit{desolate} for sadness), and Subject spans both human and
non-human entities (e.g., \textit{cockroaches}, \textit{caterpillars}
for disgust; \textit{firefighter}, \textit{bull} for anger). This
three-field structure gives $B_s$ coverage across scene, tone, and
content diversity within each emotion class, complementing $B_a$'s
appearance-operation diversity (Fig.~\ref{fig:ba_operation_diversity})
with semantic-level variation the appearance library does not
capture.
\paragraph{State extraction.}
We retain source-provided representations where available.
For EmoVerse, EEmo-Logic extracts B-A-S annotations and
semantic descriptions to form $Z_s$.
For AetherRetouch, Qwen3-VL-32B extracts the appearance state $Z_a$,
completing the representations required for dual-library retrieval.
\paragraph{Representation and indexing.}
Both libraries use 768-dimensional
\texttt{bge-base-en-v1.5} embeddings with L2 normalization
and FAISS \texttt{IndexFlatIP} for exact cosine-similarity search.
For $B_s$, B-A-S annotations and semantic descriptions are
embedded jointly as $Z_s$, with one index per target emotion.
For $B_a$, $Z_a$ is indexed through three channels:
\texttt{scene\_brief\_mood} (concatenated scene and mood text),
\texttt{tone\_color}, and \texttt{region},
yielding 18 indexes across six emotions.
Each region is embedded separately.
Region matching compares equally named regions and averages
their similarities over query regions, assigning zero to
unmatched names.

\subsubsection{Emotion-Grounded Instruction Generation}
\label{app:instruction_generation}

\paragraph{Unified retrieval.}
During offline construction, the reference target emotion
$e^*$ selects the corresponding pools in $B_s$ and $B_a$,
without filtering by source emotion.
Each search retrieves 20 neighbors, and each library returns
$K=5$ references.
For $B_a$, candidates from the three channels are merged by
record ID and re-scored using the stored embeddings.
Channel similarities are averaged with equal weights over
channels available in the query.
For $B_s$, candidates are scored by cosine similarity
between the joint semantic embeddings.
Both libraries use MMR with $\lambda=0.7$ and a pool-size
threshold of 600; larger pools use direct top-$K$ selection.
For appearance retrieval, MMR computes redundancy using
the normalized mean of the participating channel embeddings.

\paragraph{Instruction generation.}
We use DeepSeek-V4-Pro as the reasoning model $\Psi$ to jointly generate $\{e^*,u_s,u_a\}$ from textual states,
reference emotions, and retrieved evidence.
Text-only generation is the default; image-conditioned regeneration
is triggered by low retrieval confidence, weak evidence, or a
directional error detected during verification.
The reasoning model receives both reference emotions regardless of scenario,
while Scenario A/B determines the downstream planner prompt and
output schema.
Scenario A specifies the target and uses $\{e^*,u_s,u_a\}$;
Scenario B withholds it and uses
$\{e^*,u_s,u_a,\text{rationale}\}$, with the generated target
constrained to the reference and the rationale retained for
interpretability.
This access to reference targets during construction
does not extend to Scenario-B benchmark inference.
Enhancement samples ($e_0=e^*$) are assigned to Scenario B at a
50\% rate via deterministic per-record hashing; neutral-source
migration is always Scenario B, and non-neutral-source migration
is always Scenario A (\S\ref{app:data_statistics}).
Retrieved top-$K$ appearance instructions anchor $u_a$:
their editing directions and techniques must be preserved,
while the wording is adapted to the source state $Z_a^q$ rather than copied verbatim.

\paragraph{Multi-dimension verification.}
Qwen3.7-Plus~\citep{qwen2026qwen37plus} audits generated plans using the source image,
target emotion, and editing instructions.
Images are resized to a maximum side length of 1024 pixels
and encoded as JPEG with quality 90.
The audit returns pass/fail judgments for image--instruction
fit, emotion consistency, cross-instruction consistency,
and domain validity.
Strict filtering retains only samples passing all four checks.
The pipeline retains 14{,}907 of 14{,}952 source records
(99.7\%), with exclusions covering failed audits and
unresolved image paths.

\paragraph{Human verification.}
Human spot checks were conducted throughout data construction,
with two to three reviewers involved across stages.
These checks supplemented automated verification in retrieval
library construction, instruction generation, and benchmark
preparation.

\subsection{UAIMBench Construction and Splits}
\label{app:benchmark}

\paragraph{Source pool.}

UAIMBench comprises the four source categories in
Table~\ref{tab:source_pool_categories}.
For AetherRetouch, source and target emotions are obtained
using EEmo-Logic~\citep{gao2026eemo} on the input and reference
edited images, respectively.
For EmoVerse, source labels follow the Mikels-to-Ekman mapping
(\S\ref{app:retrieval_database}), with targets assigned by
the sampling rule.
Anger is absent from categories \ding{173}/\ding{174}.

\begin{table}[t]
\centering
\caption{Source composition of UAIMBench.}
\label{tab:source_pool_categories}
\small
\begin{tabular}{@{}clr@{}}
\toprule
\textbf{Category} & \textbf{Source category} & \textbf{$N$} \\
\midrule
& \textit{AetherRetouch} & \\
\ding{172} & Enhancement & 144 \\
\ding{173} & Migration from non-neutral sources & 57 \\
\ding{174} & Migration from neutral sources & 49 \\
\midrule
& \textit{EmoVerse} & \\
\ding{175} & Enhancement and migration & 350 \\
\midrule
& Total & 600 \\
\bottomrule
\end{tabular}
\end{table}

\paragraph{Scenario assignment.}
AetherRetouch follows the UAIM-14K rule (\S\ref{app:data_statistics}):
enhancement is hashed into Scenarios A and B with equal probability,
non-neutral-source migration is assigned to Scenario A, and
neutral-source migration to Scenario B.
EmoVerse retains its predefined subsets: Scenario-B enhancement,
Scenario-A enhancement, and Scenario-A migration with assigned
targets.
The benchmark thus contains 325 Scenario A and 275 Scenario B
instances.

\paragraph{Coverage and extensibility.}
UAIMBench covers diverse image content, including portraits,
multi-person images, natural scenery, cities, animals, still life,
and macro scenes, together with all six target emotions.
Its construction is rule-based: reference emotions are read by VER
from retouched pairs or taken from EmoVerse labels, migration
targets follow a fixed sampling rule, and the end-to-end subset is
stratified by content category and target emotion, so further
held-out images can be added under the same protocol.

\paragraph{Evaluation protocols.}
UAIMBench evaluates two complementary aspects.
\textbf{Planning quality} uses the full source pool under both
scenarios, with target recommendation assessed only in Scenario B.

\textbf{End-to-end realization} evaluates complete methods on
a stratified 200-instance subset (111 Scenario A instances,
59 enhancement and 52 migration, and 89 Scenario B instances;
\S\ref{subsec_setup}), measuring whether the outputs realize the
intended emotion.
Metric definitions and aggregation rules are provided in
\S\ref{app:metrics}.

\paragraph{Split integrity.}
Benchmark pools are screened before assembly.
Retouch candidates use held-out image IDs after removing
those present in executor training pools; EmoVerse candidates
exclude planner-training record IDs.
Checks over the 600-instance benchmark found no overlap
with planner training data by record ID or filename stem,
or with appearance-executor training/validation data and
$B_a$ by retouch image ID.

\section{Implementation Details}
\label{app:implementation}

\subsection{Two-Stage Training Configuration}
\label{app:training}

\paragraph{Parameter scope.}
Following \S\ref{sec:emoweave}, the two stages update disjoint parameters
with different objectives.
\textbf{Planner.}
We fully fine-tune the understanding tower, including the vision
encoder path and language/output head, and freeze generation-related
MoT expert blocks and patch encoding/decoding layers
(\texttt{requires\_grad=False}) before optimizer construction.
Training uses cross-entropy only, with image-generation loss
weight set to zero.
\textbf{Executor.}
Semantic and appearance editing share the same trainable scope:
generation-side MoT expert blocks and patch encoding/decoding layers
are fully fine-tuned, while the understanding tower and LLM remain
frozen.
Understanding loss is disabled and image-generation loss weight
is 1.0; no separate semantic-reasoning adaptation is performed.

\paragraph{Training schedule.}
Table~\ref{tab:training_schedule} summarizes the runs.
Stage 1 starts from the official backbone checkpoint, and all
Stage-2 variants from the same planner-adapted checkpoint.
The semantic-only and appearance-only variants correspond to the
w/o App.Exe and w/o Sem.Exe rows of Tab.~\ref{tab:training_ablation_main}; the final model
trains on both in a single Mix SFT run, mixing single-type pairs
from the two heterogeneous sources within each batch.
Appearance pairs are selected from a 23{,}980-pair training split
by requiring a long edge of at least 768 pixels and a short edge
of at least 512 pixels.
The 9{,}796 semantic pairs $(I_0,u_s,I_s)$ are built from UAIM-14K
by generating $I_s$ from $(I_0,u_s)$ with
FireRed-Edit~\citep{fireredimageedit2026}, without resolution
filtering.
\begin{table}[t]
\centering
\caption{Training schedules. Data counts are planning instances
(Stage 1) or editing pairs (Stage 2). All learning rates are constant.}
\label{tab:training_schedule}
\small
\setlength{\tabcolsep}{4pt}
\begin{tabular}{@{}lrccc@{}}
\toprule
\textbf{Stage / variant}
& \textbf{Data}
& \textbf{Epochs}
& \textbf{Steps}
& \textbf{LR} \\
\midrule
Stage 1: Planner & 14{,}907 & 2 & 112 & $5\times10^{-5}$ \\
Stage 2: Appearance-only & 13{,}537 & 1 & 160 & $1\times10^{-5}$ \\
Stage 2: Semantic-only & 9{,}796 & 1 & 116 & $1\times10^{-5}$ \\
Stage 2: Mix SFT & 23{,}333 & 1 & 276 & $1\times10^{-5}$ \\
\bottomrule
\end{tabular}
\end{table}

\paragraph{Engineering configuration.}
We use the official SenseNova-U1.5-8B-MoT-Preview backbone on
8$\times$H20 GPUs with weight parallelism WP=8, TP=1, PP=1,
ZeRO-1 disabled, and gradient accumulation 1.
The optimizer is AdamW
($\beta_1=0.9$, $\beta_2=0.95$, $\epsilon=10^{-8}$)
with zero weight decay.
Sequence lengths are 28{,}672 for Stage 1 and 23{,}000 for Stage 2;
both stages use native dynamic image resolution (256--2048 pixels).
We use seed 42 throughout and save model-only checkpoints each
epoch, excluding optimizer and EMA states.
Unlisted hyperparameters follow the official
\texttt{sensenovau1\_8b\_mot\_sft.py} configuration.

\subsection{Inference and Baseline Configuration}
\label{app:inference_baselines}

\paragraph{EmoWeave inference.}
A single planner call produces $(u_s,u_a)$, followed by one
unified image-editing pass.
The planner uses greedy decoding
(\texttt{do\_sample=False}, \texttt{max\_new\_tokens=2048}).
The executor uses \texttt{num\_steps=50},
\texttt{cfg\_scale=4.0},
\texttt{img\_cfg\_scale=1.0},
\texttt{cfg\_norm=none},
\texttt{timestep\_shift=3.0}, and seed 42.
CFG is applied throughout the denoising trajectory
(\texttt{cfg\_interval=(0.0, 1.0)}), and reasoning tokens
are disabled during image generation
(\texttt{think\_mode=False}).

\paragraph{Planner baselines.}
We evaluate InternVL3.5-8B/38B, Qwen3-VL-8B/32B,
SenseNova-U1.5-8B, InternVL-U, and BAGEL-7B zero-shot,
without fine-tuning on UAIM-14K.
All use official HuggingFace checkpoints run locally.
SenseNova-U1.5-8B is the unadapted backbone and also serves
as the no-adaptation reference in the training-stage ablation
(Tab.~\ref{tab:training_ablation_main}).

\paragraph{Generation-side baselines.}
These also use official HuggingFace checkpoints run locally.
General editors are FireRed-Edit, Qwen-Image-Edit-2511, BAGEL, and
InternVL-U, the last two with official default configurations.
Specialized baselines are EmoEdit and EmoStyle (Scenario A only,
following their original protocols) and VeraRetouch.
Throughout, as in Tabs.~\ref{tab:autonomous_edit}--\ref{tab:end2end_assigned}, VeraRetouch uses its
Style variant for Scenario-A migration and its Auto variant
otherwise.
All baseline prompts and instruction templates will be released.

\section{Evaluation Protocol}
\label{app:evaluation}

\subsection{Metric Definitions and Aggregation}
\label{app:metrics}

\paragraph{Planning quality.}
We evaluate five aspects.
\textit{Target recommendation accuracy} (Recommend Acc.\ in
Tab.~\ref{tab:planner_quality}) is assessed in Scenario B and macro-averaged over
the six emotions:
\[
\mathrm{Acc}
=
\frac{1}{6}\sum_{k\in\mathcal{E}}
\frac{1}{|\mathcal{D}_{B,k}|}
\sum_{i\in\mathcal{D}_{B,k}}
\mathbb{1}[\hat e_i^*=e_i^*],
\]
where $\mathcal{D}_{B,k}$ contains Scenario-B samples with
reference target emotion $k$.
\textit{State Grounding} assesses alignment with the source image
and emotional objective;
\textit{Executability} assesses whether an editor can directly
follow the instructions;
\textit{Instruction Coherence} assesses consistency between
semantic and appearance instructions.
These dimensions are rated on a 1--5 scale and divided by 5.
\textit{Overall Quality} is a separate holistic score.
All ratings come from two judges,
Gemini-3.1-Pro~\citep{googledeepmind2026gemini31pro} and
GPT-5.5~\citep{openai2026gpt55}.

\paragraph{End-to-end realization.}
We use EEmo-Logic~\citep{gao2026eemo} as the visual emotion
recognizer (VER) over Ekman-6 plus neutral.
For a subset of $N$ samples,
\[
\begin{aligned}
\mathrm{EmoACC}
&=
\frac{1}{N}\sum_i
\mathbb{1}[\mathrm{VER}(I_i^*)=e_i^*],\\
\mathrm{Emo\text{-}S}
&=
\frac{1}{N}\sum_i
\left[
P_{\mathrm{VER}}(e_i^*\mid I_i^*)
-
P_{\mathrm{VER}}(e_i^*\mid I_{0,i})
\right].
\end{aligned}
\]
EmoACC counts top-1 hits, whereas Emo-S, ranging from $-1$ to $1$,
captures graded shifts in target-emotion probability.
\textbf{Semantic} and \textbf{Appearance} are blind VLM ratings
(1--10) of how well the respective edits serve the target emotion;
\textbf{Aesthetic} and \textbf{Quality} are UniPercept no-reference
scores (0--100).

\paragraph{Aggregation.}
Planning metrics are macro-averaged over the six target emotions
within each scenario, and end-to-end metrics are means over each
reported subset; ratings from the two judges are first averaged per
sample.

\subsection{Judge Rubrics and Prompts}
\label{app:judging}

For HCRA supervision validation, each judge independently rates
semantic coherence, emotion consistency, instruction coherence, and
domain validity (1--5) and overall quality (1--10).
Method identities are hidden, and candidate order is shuffled with
deterministic sample-specific permutations.
Full prompts for all evaluations will be released with the
evaluation code.

\renewcommand{\dbltopfraction}{0.85}
\renewcommand{\dblfloatpagefraction}{0.6}
\renewcommand{\topfraction}{0.85}
\renewcommand{\textfraction}{0.1}
\renewcommand{\floatpagefraction}{0.6}
\setcounter{topnumber}{3}
\setcounter{totalnumber}{4}
\raggedbottom
\section{Limitations}
\label{sec:limitations}

EmoWeave is built on SenseNova-U1.5-8B-MoT; this paper does not
evaluate adaptation of other UMM architectures or model scales. The current formulation is limited to post-capture editing and does not address capture-time decisions such as composition, framing, or lighting. It also models emotional expression at the single-image level, leaving temporal or narrative settings such as photo sequences and video unexplored. User-specific emotional preferences are not considered. Finally, edits may misrepresent emotional intent or be used misleadingly, especially for images of people, requiring attention to consent, privacy, and data licensing.

\end{document}